%% file: paper-v1.5.tex
\RequirePackage{fix-cm}
\documentclass{gtech}
\input{realtime-venus-1.5/preamble}

\title{\fontsize{20}{24}\selectfont
\textcolor[HTML]{0369FF}{\modelnametext}: Faster Responses, Enhanced Streaming Understanding, and Native Tool Use in Full-Duplex Interaction}
\author[\*]{%
  \makebox[\linewidth][s]{Venus Team, Ant Group\hspace{1.8em}Tsinghua University\hfill{\normalfont\fontsize{9.5}{11}\selectfont\textbf{Date:} Dec 24, 2026}}
}

\newcommand{\ProjectURL}{https://realtime-venus.github.io/}
\newcommand{\HFModelURL}{https://huggingface.co/inclusionAI/Realtime-Venus-Omni-1.5}
\newcommand{\MSModelURL}{https://www.modelscope.cn/models/inclusionAI/Realtime-Venus-Omni-1.5}
\renewcommand{\gtechdatalist}{%
  \normalfont\fontsize{9.5}{11}\selectfont
  \noindent
  \begin{tabular}{@{}l@{\hspace{0.9em}}l@{}}
    \textbf{Project:} & \href{\ProjectURL}{\ProjectURL}\enspace
    \textbf{Model:}\enspace
    \href{\HFModelURL}{\raisebox{-0.15em}{\includegraphics[height=1.05em]{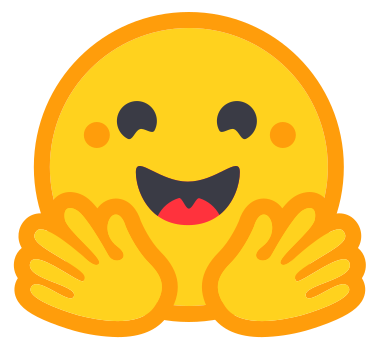}}}\hspace{0.25em}%
    \href{\MSModelURL}{\raisebox{-0.15em}{\includegraphics[height=1.05em]{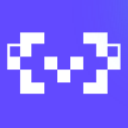}}}\\[4pt]
    \textbf{Code:} & \href{https://github.com/inclusionAI/Realtime-Venus-Omni-1.5}{https://github.com/inclusionAI/Realtime-Venus-Omni-1.5}
  \end{tabular}%
}

\patchcmd{\mymaketitle}{\abstractlist\par}{\vskip -0.42cm\abstractlist\par}{}{\PackageError{venus}{Unable to adjust abstract spacing}{}}
\input{realtime-venus-1.5/sections/0_abstract}

\begin{document}
\input{realtime-venus-1.5/paper.tex}

\end{document}

%% file: realtime-venus-1.5/preamble.tex
\usepackage{amsmath,amssymb}
\usepackage{multirow,bigdelim}
\usepackage{longtable}
\usepackage{tabularray}
\UseTblrLibrary{booktabs}
\usepackage{wrapfig}
\usepackage[most]{tcolorbox}
\usepackage{xcolor}
\usepackage{xurl}
\usepackage{colortbl}
\usepackage{caption}
\usepackage{pifont}
\usepackage{booktabs}
\usepackage{makecell}
\usepackage{tabulary}
\usepackage{fontawesome5}
\usepackage{bbding}
\usepackage{multicol}
\usepackage{graphicx}
\usepackage{microtype}
\usepackage{enumitem}
\usepackage{tikz}
\usepackage{placeins}
\usepackage{CJKutf8}
\usepackage{flafter}
\usetikzlibrary{arrows.meta,positioning,fit,calc}
\usepackage{pdfrender}

\DeclareFontShape{T1}{optimistic}{b}{n}{<-> s * [0.88] assets/optimistic}{}
\DeclareFontShape{T1}{cmvtt}{b}{n}{<->ssub*cmvtt/m/n}{}

\providecommand{\dtoken}[1]{\mbox{\normalfont\ttfamily\detokenize{#1}}}

\newcommand{\modelbold}{%
  \pdfrender{TextRenderingMode=FillStroke,LineWidth=0.66pt}%
}

\usepackage{tabularx}
\usepackage{array}

\makeatletter
\@ifpackageloaded{natbib}{}{\usepackage[authoryear,round,sort]{natbib}}
\AtBeginDocument{%
  \NAT@longnamesfalse
  \def\NAT@sort{\@ne}%
  \setcitestyle{authoryear,round,semicolon,aysep={,},yysep={,}}%
  \let\cite\citep
  \let\citet\citep
  
}
\makeatother

\ifdefined\DeclareUnicodeCharacter
  \DeclareUnicodeCharacter{FF0C}{,}
\fi

\renewcommand{\title}[1]{%
  \newcommand{\titlelist}{{\huge\fontfamily{optimistic}\fontseries{m}\selectfont #1}}}

\newcommand{\modelnametext}{Realtime-Venus-Omni-1.5}
\newcommand{\vonemodeltext}{Realtime-Venus-Omni}
\newcommand{\systemname}{{\fontseries{m}\selectfont\texttt{\modelnametext}}}
\newcommand{\vonemodel}{{\fontseries{m}\selectfont\texttt{\vonemodeltext}}}
\newcommand{\vonesystemname}{{\fontseries{m}\selectfont\texttt{Realtime-Venus}}}
\newcommand{\omnimodel}[1][]{{\fontseries{m}\selectfont\texttt{#1\vonemodeltext}}}

\newcommand{\harnessname}[1][]{{\fontseries{m}\selectfont\texttt{#1Realtime-Venus-Harness-1.5}}}

\definecolor{prompt}{HTML}{5F84E4}
\definecolor{img}{HTML}{820100}
\definecolor{omniColor}{HTML}{2F6BFF}
\definecolor{audioColor}{HTML}{00A88F}
\definecolor{delegateColor}{HTML}{8A56AC}
\definecolor{ledgerColor}{HTML}{F2A900}

\newlength\savewidth

\newtcolorbox{designbox}[1][]{
  enhanced,
  breakable,
  colback=blue!2,
  colframe=blue!40!black,
  boxrule=0.5pt,
  arc=2pt,
  left=6pt,
  right=6pt,
  top=5pt,
  bottom=5pt,
  #1
}

\providecommand{\VenusRealtimeEvalSetup}{%
  \centering
  \fontencoding{T1}\fontfamily{ptm}\fontsize{9}{11}\selectfont
  \setlength{\tabcolsep}{3pt}%
  \renewcommand{\arraystretch}{1.12}%
  \captionsetup{justification=centering,singlelinecheck=false,skip=6pt}%
  \setlength{\aboverulesep}{0.45ex}%
  \setlength{\belowrulesep}{0.45ex}}
\providecommand{\VenusRealtimeEvalHead}[1]{{\fontsize{8.5}{10}\selectfont\bfseries\shortstack[c]{#1}}}
\providecommand{\VenusRealtimeEvalNum}[2]{#1\phantom{#2}}
\providecommand{\VenusRealtimeEvalNote}[2][\linewidth]{%
  \par\vspace{3pt}%
  \begin{minipage}{#1}
  \fontsize{8}{10}\selectfont\raggedright
  \textit{Notes.} #2
  \end{minipage}}

%% file: realtime-venus-1.5/sections/0_abstract.tex
\abstract{%
\setlength{\parskip}{3pt}%
\setlength{\baselineskip}{13.6pt}%
Full-duplex multimodal models allow users and assistants to speak and listen concurrently. Our previous model, \vonemodel{}, could sustain a conversation during task execution, yet its performance was limited by interaction latency and gaps in streaming audiovisual understanding. Interaction latency arose from one-second input chunks, natural-language delegation of every tool request to the backend, and delays between video frame arrival and sampling. Streaming audiovisual understanding remained challenging when recalling earlier sounds, timing alerts, or distinguishing acknowledgments from interruptions.
{\modelbold\systemname{}} is a 9B model that retains the dual-loop architecture of \vonemodel{}. We shorten input chunks from 1\,s to 500\,ms and synchronize speech synthesis with turn-taking decisions. Native tool calling lets the frontend invoke available tools without an extra round of backend inference. 

At the system level, OmniBus optimizes transport to ensure timely delivery of audiovisual inputs, further reducing interaction latency.
A unified data pipeline covers offline, streaming, and proactive QA, full-duplex dialogue, and asynchronous task delegation. Duplex State Transition Learning (Duplex-STL) teaches when to speak, continue, or yield. OmniStream Memory extends vision-driven memory by retaining audio and visual tokens independently.
On Full-Duplex-Bench~v1, \systemname{} reduces mean turn-taking latency from 1.87 to 0.82\,s relative to its predecessor. On Full-Duplex-Bench~v3, it ranks first among evaluated open-source models with 69.0\% Pass@1 for tool use with streaming speech. \systemname{} outperforms Qwen3-Omni on seven of eight video understanding benchmarks and GPT-Realtime-2 on all five online video interaction benchmarks.\par
}

%% file: realtime-venus-1.5/paper.tex
\maketitle

\input{realtime-venus-1.5/sections/1_introduction}
\input{realtime-venus-1.5/sections/2_related_work}

\input{realtime-venus-1.5/sections/3_model_design}
\input{realtime-venus-1.5/sections/4_training_data_construction}

\input{realtime-venus-1.5/sections/5_system_design_and_implementation}
\input{realtime-venus-1.5/sections/6_experimental_evaluation}
\input{realtime-venus-1.5/sections/7_conclusion_and_future_work}

\clearpage
\bibliographystyle{realtime-venus-1.5/venus-shortrefs-20260909}
\bibliography{paper}

\clearpage
\beginappendix
\input{realtime-venus-1.5/sections/8_contributions}
\input{realtime-venus-1.5/sections/9_appendix}

%% file: realtime-venus-1.5/sections/1_introduction.tex
\begin{figure}[!htbp]
    \captionsetup{skip=5pt}
    \centering
    \includegraphics[width=\linewidth,height=0.45\textheight,keepaspectratio]{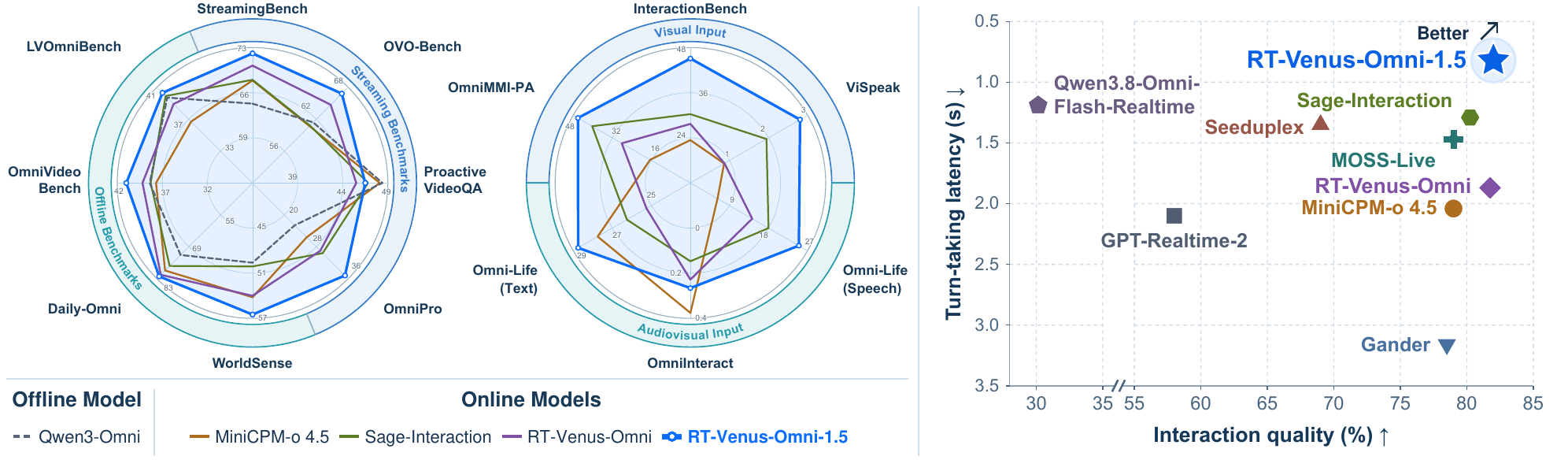}
    \caption{Video understanding (left), online video interaction (center), and full-duplex speech (right). We measure \emph{turn-taking latency} on an NVIDIA~A100 from the end of user speech to the start of the assistant's spoken reply and average it over successful smooth turns in Full-Duplex-Bench~v1. \emph{Interaction quality} on Full-Duplex-Bench~v1.5 is the unweighted mean of the response rate for user interruptions and the resumption rates for backchannels, speech directed at others, and background speech. The x-axis omits 35--55\%.}
    \label{fig:combined-radars}
\end{figure}

\section{Introduction}
\label{sec:introduction}
\widowpenalty=10000\relax
\clubpenalty=10000\relax

A full-duplex multimodal assistant must interpret speech, environmental sounds, and video even as it speaks~\citep{defossez2024moshi,cui2026minicpmo45realtimefullduplex}.
Our previous model, \vonemodel{}~\citep{zhao2026realtime}, could sustain a conversation while a backend agent worked on a task.
However, its turn-taking decisions were made only once per second, and even simple queries required an additional round of backend inference.
When video delivery was misaligned with model sampling, the assistant could act on outdated visual information.
It could also miss cues for follow-up questions or misjudge when to alert the user or yield.

To address these challenges, we introduce {\modelbold\systemname{}}, a 9B model obtained by post-training MiniCPM-o~4.5~\citep{cui2026minicpmo45realtimefullduplex} for full-duplex multimodal interaction.
We retain the dual-loop architecture of \vonemodel{} and focus on two goals: reducing interaction latency and improving streaming audiovisual understanding.

\textbf{How can we reduce interaction latency?}
We shorten the interval between turn-taking decisions, bypass backend inference for routine tool calls, and optimize audiovisual transport.

\emph{500\,ms streaming chunks.}
\vonemodel{} made turn-taking decisions only at one-second chunk boundaries. If user speech ends uniformly within a chunk, the expected wait for the next decision is 500\,ms. We halve the input chunk duration to 500\,ms, reducing that expected wait to 250\,ms before inference, synthesis, and playback (Figure~\ref{fig:streaming-chunk-duration}).
Each independently encoded audio chunk is paired with the latest frame at its onset.
At each boundary, the Thinker uses the input and dialogue history to decide whether to listen, start a reply, continue speaking, or yield.
We reconstruct turn-taking labels from timestamps and interleave reply text and speech tokens by onset time.
Playback progress controls how much text the Talker receives.

\emph{Native tool calling.}
To use tools during dialogue~\citep{chien2026moshirag,huang2026duplexomni}, \vonemodel{} delegated every tool request to a backend agent in natural language. Even a simple weather query required the backend agent to translate the request into a tool call, adding a round of inference that delayed the response.
We bypass this step for routine tasks by providing the frontend with each tool's name, description, and argument schema at session setup.
The Thinker selects a tool and generates its arguments from streaming speech and dialogue history.
A structured call can span multiple chunks and remains separate from the spoken reply.
The runtime validates the arguments against the tool's schema and dispatches the call asynchronously.
The frontend delegates complex tasks and requests for backend-only tools through the same interface.
At a later decision boundary, the assistant integrates results with any intervening corrections (Figure~\ref{fig:Venus-Realtime-overview}).

\emph{OmniBus for fresher audiovisual inputs.}
Beyond the frontend, input delivery can add latency.
If an audiovisual cue that would trigger a response
arrives just after a decision boundary, the Thinker may
have to wait another 500\,ms before responding.
OmniBus, our runtime layer for device-to-model multimodal
transport, bypasses jitter buffers on all tracks and
prioritizes audio delivery. For video, it coordinates capture, encoding, and
transmission to deliver a fresh frame just before
each decision boundary. OmniBus achieves the lowest mean Age of Information
(AoI) for both audio and video across all four network
profiles (Table~\ref{tab:omnibus-transport}).

\textbf{How can we improve streaming audiovisual understanding?}
We address this question through a unified data pipeline, Duplex State Transition Learning (Duplex-STL), and OmniStream Memory.

\emph{Unified data construction.}
We reuse the same timestamped audiovisual captions to construct training examples for question answering, full-duplex dialogue, and asynchronous task delegation (Figure~\ref{fig:training-data-overview}).
We pose selected offline questions immediately after the evidence or later to train recall.
For alerts, we compare adjacent frames to find when the user's condition first holds.
We align turns with tool calls and results, labeling turn yielding and task revision separately.

\emph{Duplex State Transition Learning.}
Shortening the decision interval increases the number of repeated listening labels during pauses. During a reply, each new input can change whether the assistant should keep speaking or yield.
We extend Proactive State Transition Learning~\citep{zeng2026onestreamer} to full-duplex dialogue.
Duplex-STL (Figure~\ref{fig:duplex-pstl}) groups positions by the transition from the previous state to the current one.
We supervise every speech onset and continuation but subsample repeated listening positions for the state loss, keeping all positions in context.
Call initiations form a separate group in annotated 500\,ms delegation trajectories.
We use a mixture of offline examples and streaming trajectories with 1\,s and 500\,ms chunks for supervised fine-tuning of the Thinker.

\emph{OmniStream Memory.}
\vonemodel{} could miss important sounds because it retrieved audio only at the timestamps of selected frames.
OmniStream Memory (Figure~\ref{fig:intrust-omni}) uses the Thinker's attention weights to select audio and visual tokens independently under separate cache budgets as the stream unfolds.
It preserves their chronological order and eliminates the need for additional retrieval at query time.

\begin{samepage}
Our contributions are threefold:
\begin{itemize}[topsep=0pt,partopsep=0pt,parsep=0pt,itemsep=3pt]
    \item \textbf{Low-latency full-duplex interaction.} We shorten input chunks from 1\,s to 500\,ms and align turn-taking labels and speech synthesis with the new chunk boundaries. This doubles the frequency of turn-taking decisions, allowing the assistant to start a reply or yield the floor sooner. On Full-Duplex-Bench~v1, mean turn-taking latency falls from 1.87\,s for \vonemodel{} to 0.82\,s for \systemname{} (Figure~\ref{fig:combined-radars},~right).
    \item \textbf{Native tool calling.} The frontend can call tools directly, reducing latency for routine queries by skipping an extra round of backend inference. \systemname{} ranks first among evaluated open-source models on the Full-Duplex-Bench~v3 tool-use benchmark, achieving 69.0\% Pass@1 with streaming speech input (Table~\ref{tab:voice-tool-results}).
    \item \textbf{Unified data pipeline for omni-modal interaction.} We develop a unified data pipeline that reuses dense audiovisual captions to generate training examples for offline, streaming, and proactive QA, full-duplex dialogue, and asynchronous task delegation (Figure~\ref{fig:training-data-overview}). Trained on this diverse mix of examples, \systemname{} outperforms Qwen3-Omni on seven of eight video understanding benchmarks and GPT-Realtime-2 on all five online video interaction benchmarks (Tables~\ref{tab:eval_video_summary} and~\ref{tab:eval-online-interaction}).
\end{itemize}
\end{samepage}
\widowpenalty=150\relax
\clubpenalty=150\relax

%% file: realtime-venus-1.5/sections/2_related_work.tex
\section{Related Work}
\label{sec:related-work}

\subsection{Omni-Modal Understanding}
\label{sec:related-omni}

\textbf{Offline audiovisual understanding.}
A question about a recorded video may require matching a sound to a visible action~\citep{lin2025audio} or linking a spoken reference to an event in a later scene.
To align audio and video sampled at different rates, Qwen2.5-Omni and Qwen3-Omni~\citep{xu2025qwen2,xu2025qwen3omni} encode both streams on a shared time axis.
Qwen3.5-Omni, Qwen3.8-Omni-Flash, and WeMM-Video~\citep{qwen2026omni35,qwen2026omni38,tang2026wemmvideo} also represent timing explicitly through textual timestamps.
While alignment tells the model which observations coincide, a question may depend on evidence spread across several events.
video-SALMONN~2+~\citep{tang2025videosalmonn2} uses detailed audiovisual captions to improve video question answering, and AV-Flamingo~\citep{ghosh2026avflamingo} progressively extends training from local perception to reasoning across events.
OmniReasoning~\citep{lin2026omnireasoning} makes the link between evidence and answers explicit by constructing questions whose answers depend on timestamped clues from both modalities.

\textbf{Streaming audiovisual understanding.}
In a live stream, a model may see an action before it hears the words that explain it.
ROMA~\citep{tian2026roma} aligns incoming audio and video in synchronized units, while MiniCPM-o~4.5, DuplexOmni, and Wan-Streamer~\citep{cui2026minicpmo45realtimefullduplex,huang2026duplexomni,huang2026wanstreamer} continue to process both streams as they generate speech.
Omni-Streaming Thinking~\citep{du2026omnistreaming} uses later observations to verify or revise tentative interpretations.
The timing of evidence also matters when adapting offline video QA to streaming interaction.
TileStream~\citep{zhang2026tilestream} uses a common input format for both settings, inserting questions as they arrive during streaming.
Prior work has combined multimodal skills by merging task-specific
LoRA adapters~\citep{shi2026prism} or by training jointly on
chat-style video QA and full-duplex dialogue, as in
Sage-Interaction~\citep{xu2026sageinteraction}.
Our earlier model, \vonemodel{}~\citep{zhao2026realtime}, also combined offline understanding and streaming dialogue in a single training stage.
{\modelbold\systemname{}} extends this approach in two ways.
We train the model to describe the same video at multiple levels of detail, from a concise summary to a sequence of timestamped events.
We also pair selected offline text questions with spoken questions in the stream, keeping the target answer fixed and asking each spoken question only after the evidence needed to answer it becomes available.

\subsection{Audio Understanding and Speech Generation}

SALMONN~\citep{tang2024salmonn} integrates speech and general
audio encoders into a single language model.
Qwen2-Audio~\citep{chu2024qwen2audio} follows spoken instructions
amid competing voices and background noise.
Answering a question such as ``Who was speaking when the alarm
went off?'' also requires temporal grounding and speaker attribution.
Audio Flamingo Next~\citep{ghosh2026audioflamingonext} grounds
intermediate reasoning steps in timestamped segments of long
recordings.
Qwen-Audio-3.1-ASR~\citep{bian2026qwenaudio31asr} assigns speaker
labels and timestamps to overlapping utterances offline, while
VibeVoice-ASR-Streaming~\citep{tu2026vibevoiceasrstreaming} produces
speaker-attributed transcripts online with a short lookahead.

SpeechGPT~\citep{zhang2023speechgpt} generates speech by
predicting a sequence of discrete speech units.
To synthesize speech from partial text,
CosyVoice~2~\citep{du2024cosyvoice2} interleaves blocks of
text and speech tokens at a fixed ratio.
Qwen3-TTS~\citep{hu2026qwen3tts} can begin predicting
acoustic tokens as soon as the first text token arrives.
In both Qwen3-TTS-12Hz and StepAudio~3~Gen~\citep{lin2026stepaudio3gen},
the backbone predicts the first code of each audio frame
and a separate module predicts the remaining codes.
In \systemname{}, the Talker incrementally predicts S3 speech tokens from
the Thinker's text and hidden states.
A streaming flow-matching decoder converts these tokens
into speech.
The system paces text generation to match playback and
can revise the unspoken portion of a reply if the user
interrupts.

\subsection{Proactive and Full-Duplex Interaction}
\label{sec:related-interaction}

A proactive assistant must decide when an event warrants a response without a new question~\citep{wang2026mossvl}.
LiveStar~\citep{yang2025livestar} makes the choice between speaking and remaining silent part of decoding.
MMDuet2~\citep{wang2026mmduet2} uses multi-turn reinforcement learning to reward both timing and accuracy.
ALIVE~\citep{li2026alive} also learns when to ask the user for feedback during an ongoing task.
VideoChat3~\citep{li2026videochat3} and LiveCue~\citep{yang2026livecue} explore proactive interaction with open video MLLMs and frozen VLMs, respectively.

A full-duplex assistant must also interpret speech that overlaps its own~\citep{orantqing2026gander}. Full-Duplex-Bench~v1.5~\citep{lin2026fullduplexbench} distinguishes interruptions that call for a response from backchannels, speech directed at someone else, and background speech, where continuing is usually appropriate.
Moshi~\citep{defossez2024moshi} models the two speakers in parallel audio streams, allowing their speech to overlap without explicit turn segmentation.
JoyAI-Talker~\citep{bai2026joyaitalker} makes turn control explicit through Joy-Duplex, which predicts interaction states during streaming generation.
Qwen-Audio-3.1-Realtime~\citep{bao2026qwenaudio31} extends this coordination to decisions about when to speak and when to act.
MiniCPM-o~4.5~\citep{cui2026minicpmo45realtimefullduplex} supports both proactive and full-duplex interaction through Omni-Flow, which aligns incoming observations and outgoing speech on a common timeline.

\subsection{Streaming Memory}
\label{sec:related-memory}

Streaming memory enables models to access historical evidence beyond a bounded context window. SAVEMem~\citep{wu2026semantic} adapts the retrieval scope to incoming queries, while \vonemodel{}~\citep{zhao2026realtime} retrieves historical frames through query--visual matching and recovers temporally aligned audio. However, proactive interaction requires continuous access to historical evidence even in the absence of new user queries. OneStreamer~\citep{zeng2026onestreamer} addresses this challenge by learning to generate time-grounded captions and event summaries during streaming perception.

Another line of work maintains compact key--value (KV) caches during streaming inference. StreamMem~\citep{yang2025streammem} employs generic query tokens to estimate visual token importance, while HERMES~\citep{zhang2026hermes} organizes visual KV representations into a hierarchical memory. For audio-visual streams, OmniMem~\citep{sun2026omnimem} introduces modality-aware budget allocation and perturbation-aware token selection. StreamOV~\citep{xie2026streamov} combines evidence-guided audio-visual memory with proactive response triggering.

\subsection{Tool Use and Asynchronous Agents}
\label{sec:related-agents}

Tool use extends language models with external capabilities. ReAct~\citep{yao2023react} interleaves reasoning and actions, while Toolformer~\citep{schick2023toolformer} learns when to invoke APIs and incorporate their outputs. In full-duplex interaction, tool use introduces an additional challenge of coordinating external execution with continuous perception and speech generation. DuplexSLA and NemotronLabs VoiceChat employ dedicated output channels for structured tool calls~\citep{zhang2026duplexsla,nvidia2026voicechat}, while X-Live~\citep{wu2026xlive} generates dialogue and tool commands through parallel branches. MoshiRAG~\citep{chien2026moshirag} overlaps knowledge retrieval with speech generation, and GPT-Realtime~\citep{openai2025gptrealtime} supports asynchronous function calling.

Recent interaction models further explore asynchronous delegation for complex reasoning and long-running tasks. DuplexOmni~\citep{huang2026duplexomni} decouples real-time interaction from background reasoning, while JoyAI-VL-Interaction~\citep{joyai2026vlinteraction} learns to choose among silence, direct responses, and delegation. Sage-Interaction, AmphionLive, and MOSS-Live also run background tasks during live dialogue~\citep{xu2026sageinteraction,li2026amphionlive,openmoss2026mosslive}. Sophon-Realtime v2~\citep{jin2026sophon} generates speech while reasoning in parallel and delays committing to an answer until the reasoning supports it.

%% file: realtime-venus-1.5/sections/3_model_design.tex
\section{Model Design}
\label{sec:omni}
Like \vonemodel{}~\citep{zhao2026realtime}, \systemname{} retains the Omni-Flow architecture of MiniCPM-o~4.5~\citep{cui2026minicpmo45realtimefullduplex}.
The model adopts a Thinker--Talker architecture, where the Thinker integrates temporally aligned audio and visual inputs with dialogue history to manage turn-taking and generate response text.
The Talker incrementally synthesizes speech conditioned on the generated text and the Thinker's hidden states.
This design enables simultaneous perception and speech generation on a shared causal timeline.

\begin{figure}[t]
    \centering
    \includegraphics[width=\linewidth]{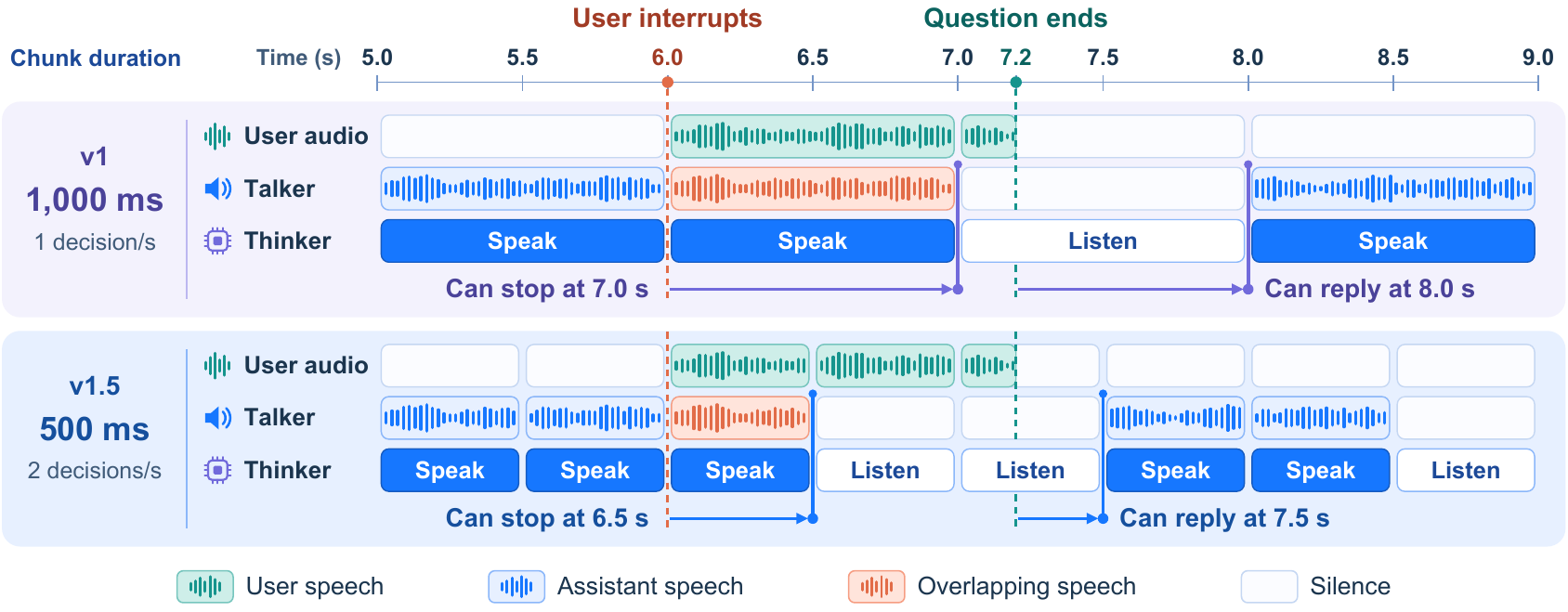}
    \caption{Effect of chunk duration on turn-taking. If question end times are uniformly distributed within a chunk, the expected wait for the next decision falls from 500 ms to 250 ms. These times exclude inference, speech synthesis, and playback delays.}
    \label{fig:streaming-chunk-duration}
\end{figure}

\subsection{Latency Optimization for Interaction and Delegation}
\label{sec:latency-optimization}

To reduce interaction latency, we shorten the wait for a turn-taking decision and let the frontend call registered tools directly for routine spoken requests.

\subsubsection{Shorter Chunks for More Responsive Turn-Taking}
\label{sec:duplex-latency}

With one decision per second, \vonemodel{} could take nearly a second to yield after an interruption.
We halve the Thinker's decision interval to 500\,ms.
At each boundary, the Thinker uses the latest audio, any accompanying video frame, and the dialogue history to decide whether to listen (\dtoken{<|listen|>}), start or continue a reply (\dtoken{<|speak|>}), or yield (\dtoken{<|interrupt|>}).

In Figure~\ref{fig:streaming-chunk-duration}, the user interrupts at 6.0\,s and finishes the question at 7.2\,s.
The assistant can now yield at 6.5\,s instead of 7.0\,s and decide to reply at 7.5\,s instead of 8.0\,s.
For a question ending \(U\) seconds into a chunk of duration \(\Delta\), the wait for the next decision is \(W=\Delta-U\).
If \(U\sim\mathrm{Uniform}(0,\Delta)\), the expected wait is \(\mathbb{E}[W]=\Delta/2\), which falls from 500\,ms to 250\,ms. To keep the input current at each decision boundary, OmniBus prioritizes audio and schedules video capture and delivery around the Thinker's sampling times (Section~\ref{sec:omnibus-transport}).

\textbf{Training data alignment.}
We use the original timestamps to reconstruct training targets at 500\,ms intervals.
For both audio-only and audiovisual data, we encode each block of 8,000 samples at 16\,kHz independently to exclude future speech. When video is present, we pair each block with the latest frame available at its start.
We assign \dtoken{<|speak|>} to the first boundary at or after the annotated reply onset and group subsequent words by their aligned start times.

\textbf{Talker synchronization.}
We adapt Time-Aligned Interleaving (TAIL) from MiniCPM-o~4.5~\citep{cui2026minicpmo45realtimefullduplex} to align the Talker's output with the Thinker's 500\,ms decision boundaries.
During training, we use onset timestamps to interleave response text and S3 speech tokens as \(Y_1,S_1,Y_2,S_2,\ldots\).
For each interval \(I_k=[(k-1)\Delta,k\Delta)\) with \(\Delta=500\,\mathrm{ms}\), \(Y_k\) contains the text tokens of words that begin in \(I_k\), and \(S_k\) contains the S3 tokens that begin in \(I_k\).
For example, a word spanning 480--640\,ms appears only in \(Y_1\), while its S3 tokens span \(S_1\) and \(S_2\).
This lets the number of text tokens per chunk vary with speaking rate and pauses.
At inference, we adjust how much text the Talker receives at each boundary based on cumulative playback progress.

\subsubsection{Native Tool Calling and Backend Delegation}
\label{sec:stream-serialization}

Once the assistant recognizes a spoken request, delegation can introduce another delay.
Even for a battery check, \vonemodel{} had to wait for a backend agent to turn a natural-language instruction into a tool call.
In \systemname{}, the frontend can select the tool and supply its arguments directly from streaming speech, saving a round of backend inference.

The frontend receives tool descriptions and schemas at setup. It can reply, ask for clarification, or call a tool.
For complex tasks or tools unavailable to the frontend, the model calls \mbox{\texttt{ask\_backend}} with a self-contained task description in natural language.
Both paths use the same JSON fields, \texttt{name} and \texttt{arguments}.

\textbf{Asynchronous execution.}
The frontend generates each call in a private \dtoken{<delegate>} span that may extend across chunks.
The task can use only the context available when the span opens.
As soon as the span closes, \harnessname{} validates the request identity and arguments, then dispatches the call asynchronously.
The assistant can keep listening and responding while the task runs.
In Appendix~\ref{app:example-delegate}, it reads a road sign while the backend estimates travel time.

\textbf{Result delivery.}
The harness returns the result to the originating session in a private \dtoken{<backend>} span at a subsequent chunk boundary.
The runtime excludes both private spans from speech synthesis and user-visible text.
Shortening the decision interval from 1\,s to 500\,ms gives the frontend two opportunities per second to incorporate a ready result.
The frontend uses the intervening dialogue, including any corrections to the request, to decide whether and how to report the result.

\subsubsection{OmniBus for Low-Latency Audiovisual Transport}
\label{sec:omnibus-latency}

OmniBus streams audio and video from the user device
to the Thinker. The Age of Information
(AoI) of an input is the time elapsed from its capture to its consumption by the Thinker. If the latest available input at a decision boundary
predates an audiovisual cue that would trigger a response, the Thinker may have to wait another 500\,ms before responding. A key design goal of OmniBus is to reduce AoI for both audio and video. It bypasses jitter buffers on all tracks. For audio, it reserves bandwidth and sends audio packets ahead of video packets. For video, it aligns frame capture with the Thinker's sampling schedule. Every 500\,ms, the Thinker samples the latest available video frame. The AoI of the sampled frame is the sum of the time from capture to arrival and the wait for sampling. OmniBus measures this wait for each sampled frame and reports it to the device. The device uses this feedback to advance or delay capture, aiming to deliver each target frame just before the Thinker samples it (Section~\ref{sec:omnibus-transport}).

\subsubsection{Omni Understanding}
\label{sec:omni-understanding}

Compared with \vonemodel{}, \systemname{} follows spoken instructions to monitor a scene more reliably.
It also answers questions about audiovisual events more accurately, both as the video unfolds and after viewing the full clip.
We jointly fine-tune the Thinker on offline QA, streaming QA, and proactive alerts using examples that link each request to the relevant events in timestamped audiovisual captions.

\textbf{Proactive alerts.}
\systemname{} misses fewer target events without issuing more false alarms.
The same activity may warrant an alert when it begins, when a particular step occurs, or when it ends.
Given the clip and the user's instruction, a vision--language model proposes a reply and a trigger time.
A separate verifier checks the user's condition against adjacent frames and corrects early or late triggers without changing the reply.
If the condition never holds, the training target is silence throughout the clip.
Duplex-STL supervises every speech onset while subsampling repeated listening decisions so that long waits do not dominate the loss (Section~\ref{ssec:full-duplex-pstl}).

\textbf{Grounding answers in audiovisual evidence.}
Understanding an event can require linking what a person says to a visible action or identifying which action produced a sound.
We expand offline QA with questions that draw on these connections within and across scenes.
For each video segment, we annotate visible actions, speech, and environmental sounds separately on a common timeline.
We ask the question generator to identify the intervals that support each answer, cite what is visible or audible in each one, and skip questions with insufficient evidence.
For follow-up questions, we also record which earlier dialogue turn the answer depends on.

\textbf{Real-time perception and event recall.}
A user may ask about an event as soon as it happens or
return to it after the scene has changed. Realtime-Venus-Omni-1.5 interprets the current scene more accurately and recalls earlier actions and sounds more reliably than its predecessor. We turn selected offline QA pairs into spoken exchanges by
keeping the answer fixed and varying when the user asks the question. Our streaming QA data include spoken questions asked both immediately after an event and later, when the scene may have changed (Section~\ref{sec:av-streaming-qa}). For questions about the
current scene, we mix the question into the soundtrack as soon as the last supporting interval ends.
To train recall, we introduce a delay between the event and the question. 

During data construction, we know which intervals support each answer.
At inference, a question may arrive after the relevant evidence has left the live window.
With a fixed memory budget, the Thinker must decide which audio and visual cues to retain before it knows what the user will ask.

\subsubsection{OmniStream Memory}
\label{ssec:omni-memory}

\begin{figure}[t]
    \centering
    \includegraphics[width=\linewidth]{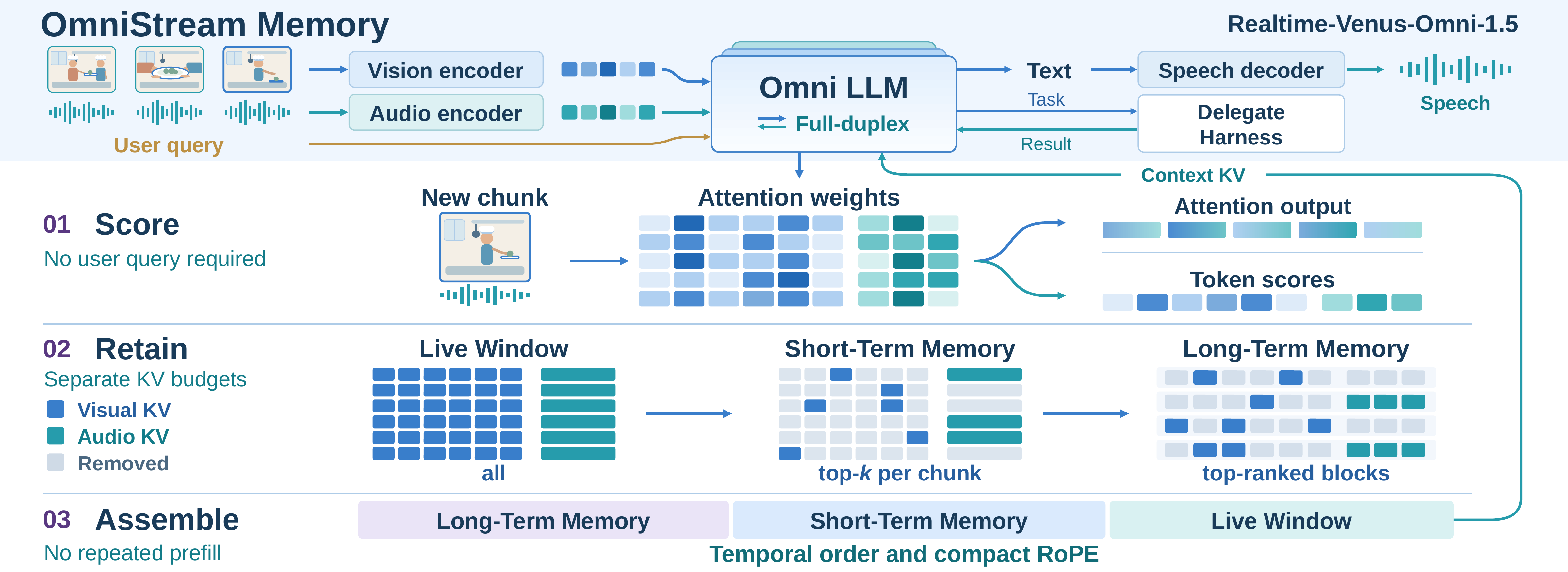}
    \caption{OmniStream Memory in \systemname{}. Each incoming chunk updates token scores. The model retains selected audio and visual tokens under separate KV budgets and reuses them in chronological order.}
    \label{fig:intrust-omni}
\end{figure}

\vonemodel{} used visual features alone to decide which frames to store and retrieve.
It stored audio separately and used the timestamps of the retrieved frames to recover the corresponding audio. In \systemname{}, OmniStream Memory (Figure~\ref{fig:intrust-omni}) reuses the Thinker's attention weights to score and retain both audio and visual tokens as the stream unfolds.
It retains sound independently of video frames without retraining or retrieval at query time.

\textbf{Scoring.}
At layer $\ell$, we score each token $i$ in the live window or short-term memory by attention from later chunks $\mathcal{T}_i$.
Per chunk $t$, we average post-softmax weights $A_{ji}^{(\ell,h)}$ over all $H$ heads and incoming audiovisual tokens $j\in\mathcal{M}_t$, then average across chunks.
\begin{equation}
    s_i^{(\ell)} = \frac{1}{|\mathcal{T}_i|} \sum_{t \in \mathcal{T}_i} \frac{1}{H|\mathcal{M}_t|} \sum_{h=1}^{H} \sum_{j \in \mathcal{M}_t} A_{ji}^{(\ell,h)}.
    \label{eq:streaming-attention-scoring}
\end{equation}

\textbf{Retention.}
The \emph{live window} keeps all audiovisual tokens.
As each chunk leaves the window, \emph{short-term memory} retains the top-$k$ visual tokens per frame and the highest-scoring audio token in each local time interval.
We freeze scores when the oldest entries move into \emph{long-term memory}.
Each modality has a fixed KV budget.
Across chunks, we rank visual tokens individually and audio blocks by the mean score of their tokens.

\textbf{Cache assembly.}
At each layer, we order the retained entries chronologically and apply rotary position embeddings (RoPE) to the unrotated keys at consecutive positions, leaving the values unchanged.
The Thinker reuses this cache without reprocessing earlier chunks.

\subsection{Full-Duplex Interaction}
\label{sec:full-duplex-interaction}

\textbf{Explicit interruption signaling.}
The Thinker emits \dtoken{<|interrupt|>} to yield
mid-reply and \dtoken{<|turn_eos|>} to mark a completed
reply. The dedicated \dtoken{<|interrupt|>} token explicitly distinguishes user-induced interruptions from natural turn completion. This distinction provides direct supervision for interruption detection and preserves the cause of turn termination in the dialogue history, enabling more precise turn-taking and context-aware recovery after interruptions.
Both precede \dtoken{<|chunk_eos|>}, which closes
only the current chunk. The assistant can thus yield at a decision boundary without finishing its sentence, while the dialogue history records why the turn ended. During training, we exclude \dtoken{<|interrupt|>}
targets from transition grouping, assign them a loss
weight of 3, and train their embedding and LM-head rows with the Thinker's LoRA adapters.

\textbf{Interruption and recovery.}
The Thinker uses the dialogue history, incoming speech,
and available visual cues to infer whether the user is
taking the floor. Background speech and remarks
addressed to others generally leave the current state
unchanged. A brief backchannel such as \textit{uh-huh}
usually invites the assistant to continue. Yielding and speaking again are separate decisions.
After each interruption, the assistant can keep
listening, resume where it left off, revise the rest
of its reply, or address a new request. If the user
withdraws the request, the assistant can remain silent.

\subsection{Training Recipe}
\label{ssec:omni-training}

We post-train \systemname{} from the MiniCPM-o~4.5 checkpoint in two stages.
In the first stage, we apply supervised fine-tuning (SFT) only to the Thinker to jointly develop multimodal understanding and real-time interaction capabilities.
Our training mixture combines offline examples and streaming
trajectories spanning visual-only, audio-only, and audio-visual inputs.
For streaming tasks, we adopt two temporal granularities of
500~ms and 1~s, enabling the model to learn when and how to respond
as multimodal information unfolds.
The acoustic decoder remains frozen throughout this stage.
In the second stage, we freeze the Thinker and fine-tune the Talker to adapt speech generation from 1\,s to 500\,ms chunks.

\begin{figure}[!htbp]
  \centering
  \includegraphics[width=\linewidth]{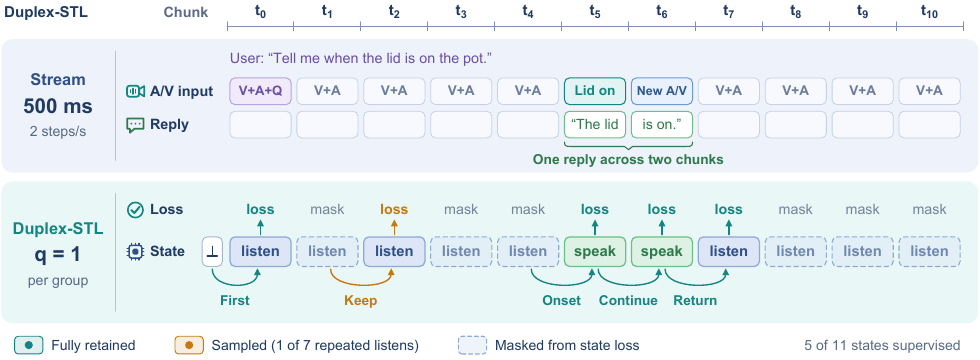}
  \caption{Duplex-STL supervises 5 of 11 states in this example with 500\,ms chunks. We retain the initial state ($t_0$), speech onset ($t_5$), continuation after new audiovisual input ($t_6$), and return to listening ($t_7$). With $q=1$, we sample one of seven repeated listening decisions ($t_2$). Dashed tokens remain in context but contribute no state loss.}
  \label{fig:duplex-pstl}
\end{figure}

\textbf{Duplex State Transition Learning.}
\label{ssec:full-duplex-pstl}
With 500\,ms chunks, long pauses can yield far more listening than speaking targets. To address this imbalance, Duplex-STL groups targets by state transition type and samples from each group separately. As new input arrives during a reply, the Thinker must decide at each chunk boundary whether to continue speaking or yield the floor. We therefore supervise every \dtoken{<|speak|>} target, including both onsets and continuations, while subsampling repeated \dtoken{<|listen|>} targets (Figure~\ref{fig:duplex-pstl}).

Before sampling, we trim trailing listening-only chunks to at most 3\,s, except in proactive all-silent negatives and annotated delegation trajectories.

For a standard trajectory, let $c_0,\ldots,c_{T-1}$ be the ordered subsequence of \dtoken{<|listen|>} ($\mathsf{L}$) and \dtoken{<|speak|>} ($\mathsf{S}$) tokens in the assistant targets before masking. We set $c_{-1}=\bot$ and group positions by $(c_{t-1},c_t)$. For each transition $a\!\to\!b$, let $n_{ab}$ be its count and $K_{ab}$ the set of positions selected for supervision. The largest group ending in $\mathsf{S}$ determines a common per-group quota $q$, with a minimum of one.
\begin{equation}
  q = \max\{1, n_{\bot\mathsf{S}}, n_{\mathsf{L}\mathsf{S}}, n_{\mathsf{S}\mathsf{S}}\},
  \qquad |K_{ab}| = \min\{n_{ab}, q\}.
  \label{eq:duplex-pstl-quota}
\end{equation}
We sample uniformly without replacement in groups larger than $q$. We always retain the first state and all speaking targets. Sequences starting with $\mathsf{L}$ keep every return to listening since $n_{\mathsf{S}\mathsf{L}}\le n_{\mathsf{L}\mathsf{S}}\le q$. In Figure~\ref{fig:duplex-pstl}, one onset ($t_5$) and one continuation ($t_6$) give $q=1$, so we select one of seven $\mathsf{L}\!\to\!\mathsf{L}$ positions. Listening-only trajectories keep the first state and one $\mathsf{L}\!\to\!\mathsf{L}$ transition, if any.

\textbf{Delegation, interruptions, and offline QA.}
In annotated 500\,ms delegation traces, we group a \dtoken{<|speak|>} immediately followed by \dtoken{<delegate>} (Section~\ref{sec:stream-serialization}) as a third state $\mathsf{D}$, leaving the token and its target unchanged. Each interval sets $q$ to the largest group size ending in $\mathsf{S}$ or $\mathsf{D}$, with a minimum of one. For each designated prefix, let $W_0$ and $W_1$ be the total weights of its listening targets before and after sampling, respectively. When $W_0>0$, we restore all listening labels in the prefix and multiply their original weights by $W_1/W_0$. This distributes the sampled weight $W_1$ across the entire prefix.

We exclude auxiliary \dtoken{<|interrupt|>} targets from transition grouping and assign them weight 3. Alongside the Thinker's LoRA adapters, we train the embedding and LM-head rows for this token. Offline QA bypasses state sampling and supervises all assistant turns.

\textbf{Training objective.}
Let $w_{bj}$ be the weight at position $j$ in example $b$ after sampling and prefix restoration. Context and masked targets have weight zero. Other targets have unit weight except for the rescaled listening targets and interruption markers above. With $\ell_{bj}=-\log p_\theta(x_{bj}\mid x_{b,<j})$, we normalize the weighted cross-entropy within each example before averaging over the batch.
\begin{equation}
  \mathcal{L}
  = \frac{1}{B}\sum_{b=1}^{B}
    \frac{\sum_j w_{bj}\,\ell_{bj}}{\max(\epsilon, \sum_j w_{bj})},
  \qquad \epsilon=10^{-8}.
  \label{eq:duplex-pstl-loss}
\end{equation}
State decisions, response text, and interruption markers share a single denominator per example. For long sequences, we compute the LM-head cross-entropy in chunks with recomputation to reduce peak activation memory.

\textbf{Training infrastructure.}
We train the Thinker on Huawei Ascend~910C NPUs using TorchTurbo with FSDP2. To avoid collective stalls when ranks process different media inputs, we shard only the Qwen3 Transformer layers and replicate the frozen audio and vision encoders in BF16. We use Ascend fused kernels for RMSNorm, RoPE, and cross-entropy, and NPU FlashAttention in the text backbone, vision encoder, and resampler. We move media metadata reads to the forward entry point and batch Whisper segments to reduce host--device synchronization. To balance visual work across ranks, we schedule inputs by squared patch count, reflecting the quadratic cost of attention. Variable-length attention in the resampler, layerwise activation recomputation, and expandable NPU memory segments reduce peak memory and fragmentation. Table~\ref{tab:ascend-training} reports the resulting training efficiency and supported clip lengths.

\par
\FloatBarrier

%% file: realtime-venus-1.5/sections/4_training_data_construction.tex
\section{Training Data Construction}
\label{sec:data}

\begin{figure}[!t]
    \centering
    \includegraphics[width=\linewidth]{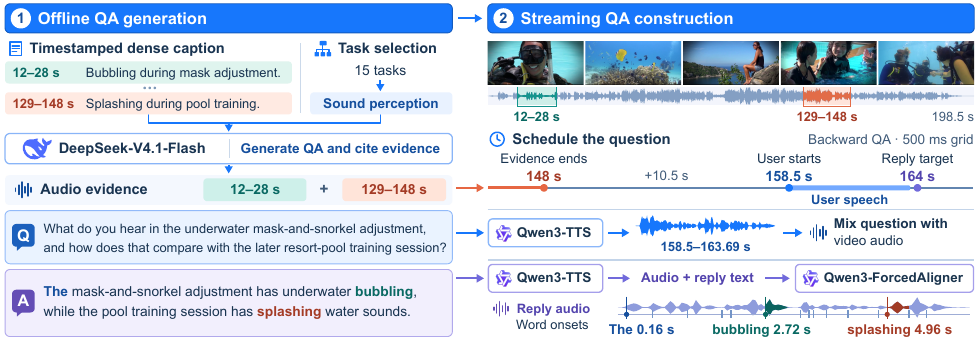}
    \caption{Offline QA generation and streaming QA construction for a sound comparison task.}
    \label{fig:av-data-pipeline}
\end{figure}

Figure~\ref{fig:training-data-overview} outlines our training data pipeline. All four branches start from timestamped dense captions (Section~\ref{sec:av-video-curation}).
The first two branches teach the assistant when to respond.
For offline QA (Section~\ref{sec:av-offline-qa}), we generate question--answer pairs and identify the video segments that support each answer.
We convert selected pairs into streaming QA (Section~\ref{sec:av-streaming-qa}) by preserving the answer and scheduling the spoken question at or after the end of the last supporting segment (Figure~\ref{fig:av-data-pipeline}).
In proactive QA (Section~\ref{sec:proactive-qa}), the instruction comes first, and the assistant waits for the target event before responding.
The remaining branches model two forms of overlap (Sections~\ref{sec:full-duplex-data} and~\ref{sec:omni-delegate}).
In full-duplex dialogue, the assistant learns to keep speaking through a brief acknowledgment but yield when the user asks a new question.
In task delegation, the conversation continues while a tool runs.

\begingroup
\makeatletter
\patchcmd{\@addtocurcol}{\@addtobot\fi}{\@addtotoporbot\fi}{}{}
\makeatother
\begin{figure}[!t]
    \centering
    \includegraphics[width=\linewidth]{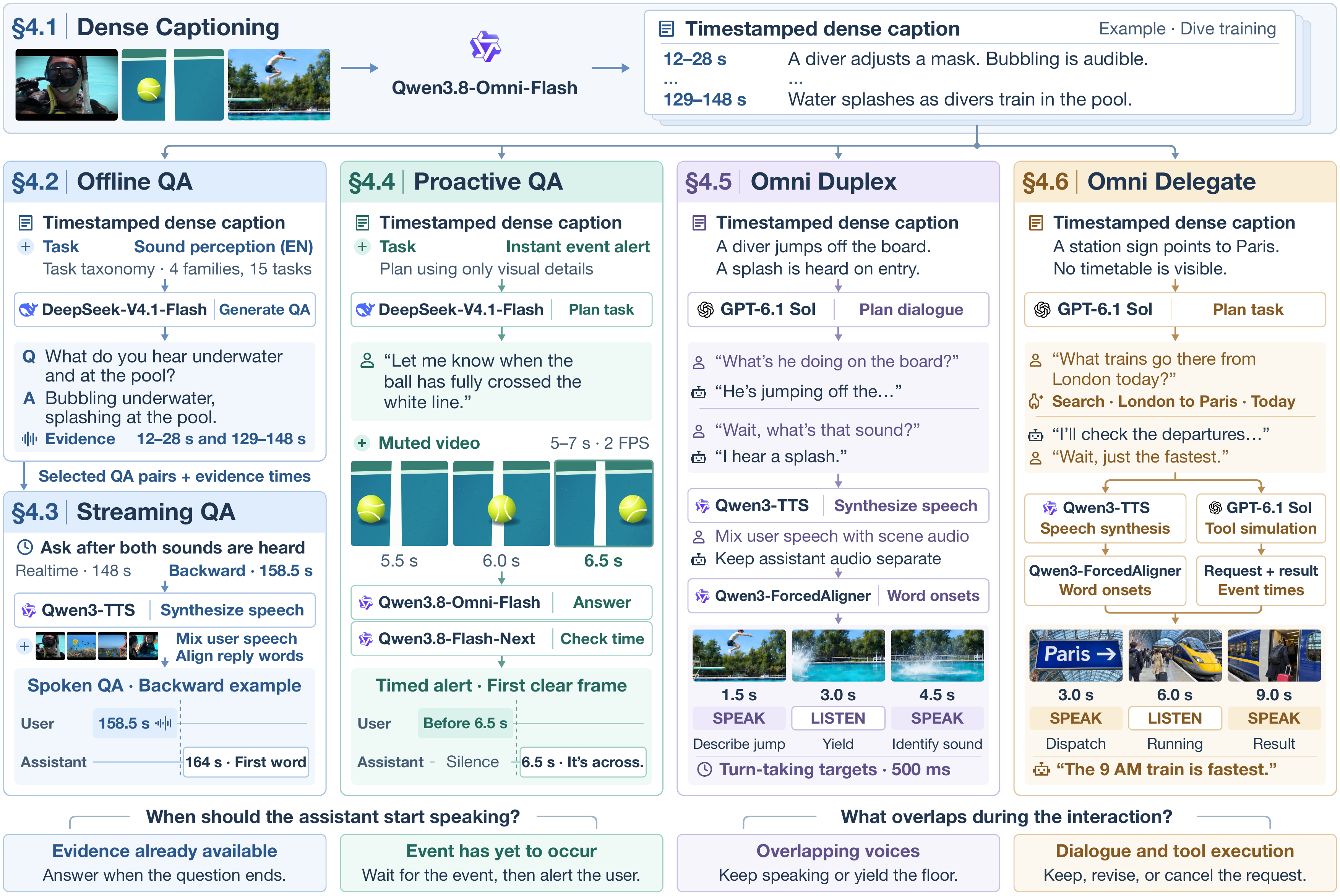}
    \caption{Overview of the training data pipeline for real-time interaction.}
    \label{fig:training-data-overview}
\end{figure}
\endgroup

\subsection{Video Curation and Dense Captioning}
\label{sec:av-video-curation}

We draw on 15 video collections from 13 datasets, including everyday footage~\citep{FineVideo,zhang2024video}, Chinese-language web videos and TV programs~\citep{yang2024vript,he2023wanjuan}, and action sequences of varying lengths~\citep{wang2019vatex,caba2015activitynet}. First-person footage~\citep{damen2022rescaling} shows how people handle objects, while film clips~\citep{rawal2024cinepilelongvideoquestion} capture reactions to dialogue. Longer videos~\citep{cai2026omnivideo100k,geng2025longvale} let us track sounds across scenes. We restrict questions about procedural requirements to COIN tutorials~\citep{tang2019coin} and select musical performances from MUSIC-AVQA~\citep{li2022music} and FineVideo. We reserve ShareGPT4Video~\citep{chen2024sharegpt4video} for video description.

We use Qwen3.8-Omni-Flash~\citep{qwen2026omni38} to generate a dense caption for each video. A new segment begins when the scene, action, conversation topic, or soundtrack changes. Each timestamped segment pairs an audiovisual description with separate annotations for visible events, speech, and non-speech sounds.

\subsection{Evidence-Grounded Offline QA}
\label{sec:av-offline-qa}

We select a task suited to the video and specify the target language (English or Chinese). Given the task instructions and the full caption from Section~\ref{sec:av-video-curation}, DeepSeek-V4.1-Flash~\citep{deepseek2026v41flash} generates a question and an answer together with the supporting time intervals. We ask the model to cite what is visible or audible in each interval and to skip questions with insufficient evidence. We group the 15 tasks into four families.

\textbf{Entity perception.}
Questions cover object identity, attributes, spatial relations, and nonmusical sounds. In Figure~\ref{fig:av-data-pipeline}, the answer compares underwater bubbling during mask adjustment (12--28\,s) with splashing during pool training (129--148\,s).

\textbf{Event reasoning.}
Questions ask what happened, in what order, and why. Procedural questions also ask which steps are necessary to achieve a particular outcome.

\textbf{Social reasoning.}
Questions ask what people feel, know, or intend and what their words and actions reveal about their attitudes and relationships.

\begin{samepage}
\textbf{Information interpretation.}
Questions ask the assistant to identify what was said or written, interpret expressions in context, or recognize musical features such as changes in instrumentation.
\par
\end{samepage}

For multi-turn dialogues in all four families, we link each follow-up to the earlier turn it depends on and to the video intervals that support its answer.

\subsection{Streaming QA Construction}
\label{sec:av-streaming-qa}

\textbf{Question timing.}
We retain the answer from each selected offline QA pair (Section~\ref{sec:av-offline-qa}). For single-turn exchanges, we schedule the question at the first available decision boundary once the last supporting interval ends (\emph{realtime}) or at a later boundary to test recall (\emph{backward}). In Figure~\ref{fig:av-data-pipeline}, the pool segment ends at 148\,s and the question starts 10.5\,s later, at 158.5\,s.

\textbf{Speech synthesis and mixing.}
We synthesize the question and answer separately with Qwen3-TTS~\citep{hu2026qwen3tts}. We mix only the question into the video soundtrack and reserve the answer recording for alignment. We discard exchanges that extend beyond the video.

\textbf{Reply alignment.}
We use Qwen3-ForcedAligner~\citep{shi2026qwen3asr} to mark the onset of each word or Chinese character in the answer recording. We remove leading silence and align the first word to the first 500\,ms decision boundary at or after the question ends (Section~\ref{sec:duplex-latency}). In Figure~\ref{fig:av-data-pipeline}, the first word starts 0.16\,s into the recording. Since the question ends at 163.69\,s, the training target for that word is 164\,s on the video timeline. We assign later words to chunks by their offsets from the first word and keep the assistant in the speaking state during pauses.

\begin{figure}[!htbp]
    \centering
    \includegraphics[width=\linewidth]{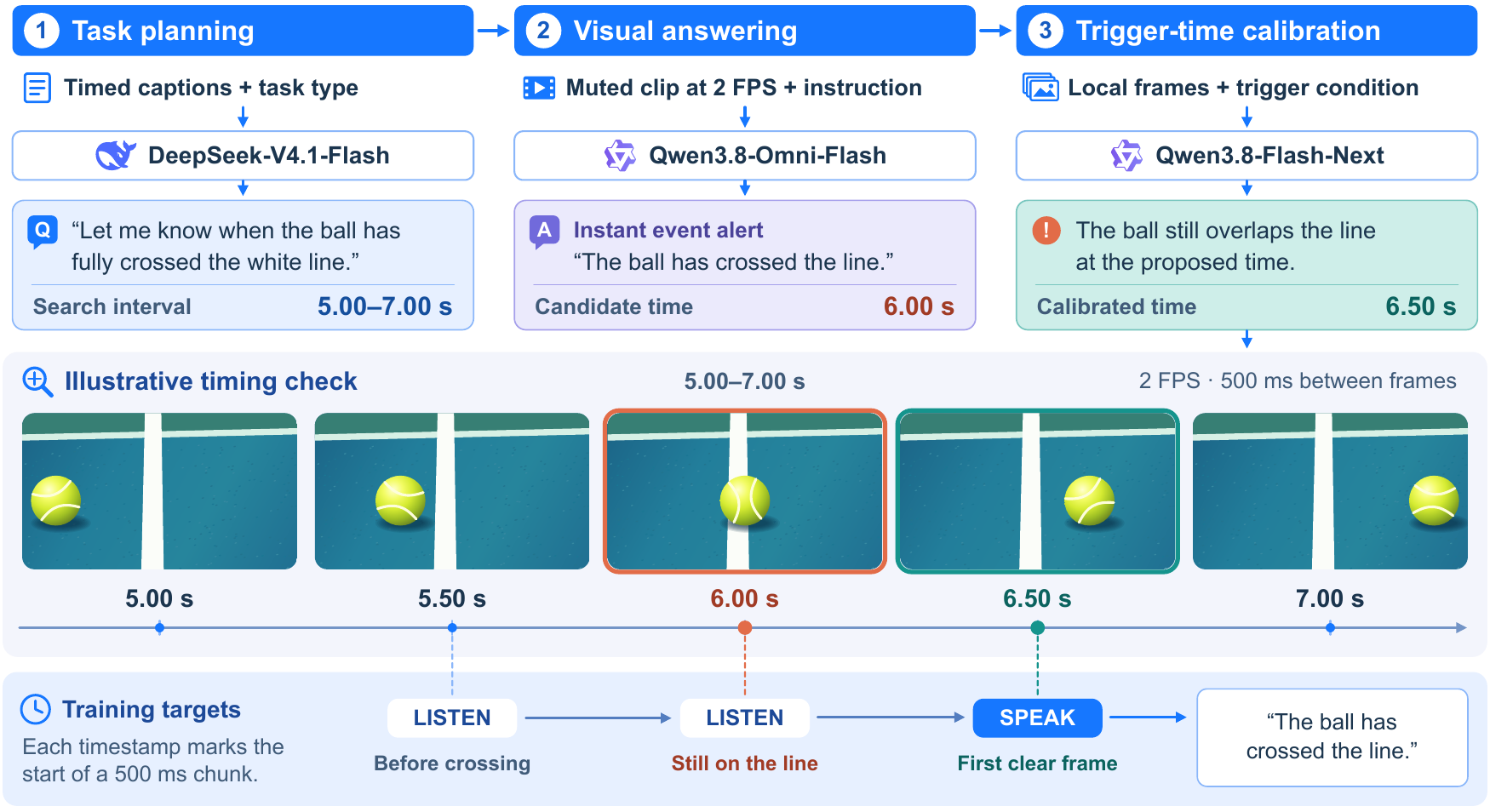}
    \caption{Proactive video QA pipeline with frame-level calibration of response timing.}
    \label{fig:proactive-timing}
\end{figure}

\subsection{Proactive QA}
\label{sec:proactive-qa}

\textbf{Task planning.}
In streaming QA, the evidence precedes the question. Here, the user gives an instruction before the event, and the event determines when to respond. A text model uses only the visual descriptions to identify events that match the task, write the instruction and trigger condition, and propose draft answers and intervals to inspect.

\textbf{Visual answering.}
We give a vision--language model the muted clip, the instruction, the target, and the trigger condition. We withhold the captions and draft answers. For each matching event, the model returns a reply, the supporting interval, and a proposed trigger time \(t_c\).

\begin{samepage}
\textbf{Trigger-time calibration.}
A separate verifier checks the trigger condition against timestamped frames around \(t_c\) and classifies the proposed time as correct, early, late, or uncertain. In Figure~\ref{fig:proactive-timing}, the ball still overlaps the line at 6.0\,s. The first frame showing the ball fully across the line is at 6.5\,s. We shift the trigger to that time and keep the reply unchanged. Later frames help locate the transition, but the evidence available by the selected time must already support the reply. If the verifier cannot confirm a time, we retain \(t_c\) and flag it as unconfirmed. The training target switches from LISTEN to SPEAK at the first 500\,ms boundary at or after the selected time.
\par
\end{samepage}

\subsection{Omni Duplex}
\label{sec:full-duplex-data}

\textbf{Dialogue planning.}
In offline QA, we link follow-ups to earlier turns (Section~\ref{sec:av-offline-qa}). Here, GPT-6.1 Sol uses dense captions to script multi-turn dialogue in which the user may speak during a reply. Each turn draws only on what is visible or audible by that point. For each overlap, the script specifies whether to continue speaking, yield, or revise the answer.

\begin{figure}[!htbp]
    \centering
    \includegraphics[width=\linewidth]{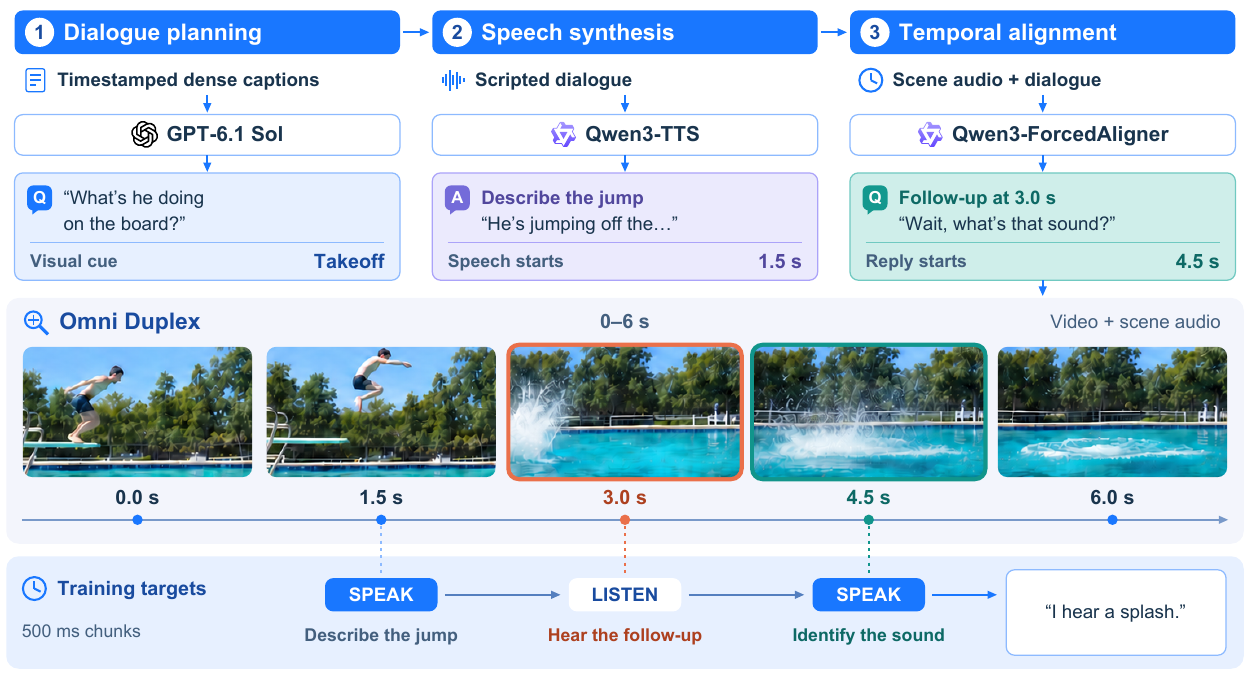}
    \caption{Omni Duplex data construction for a dialogue that shifts from a visible action to a sound.}
    \label{fig:omni-duplex}
\end{figure}

\textbf{Speech synthesis and turn-taking targets.}
As in Section~\ref{sec:av-streaming-qa}, we synthesize both speakers separately, mix only the user's speech into the soundtrack, and align the assistant's words. We preserve pauses, overlaps, and unfinished phrases. We align the assistant's word onsets with turn-taking targets on the video timeline. A brief acknowledgment leaves the target at SPEAK. In Figure~\ref{fig:omni-duplex}, the assistant starts describing the jump at 1.5\,s, switches to LISTEN for a new question at 3.0\,s, and returns to SPEAK at 4.5\,s to identify the splash.

\subsection{Omni Delegate}
\label{sec:omni-delegate}

\textbf{Task planning.}
We select scenes that require external information. Given the corresponding dense captions, GPT-6.1 Sol generates a multi-turn script together with tool requests. In addition to deciding whether to yield (Section~\ref{sec:full-duplex-data}), we label whether each follow-up should keep, revise, or cancel the pending request.

\textbf{Speech synthesis and tool simulation.}
We reuse the speech synthesis and alignment tools from Section~\ref{sec:av-streaming-qa}. While synthesizing speech, we use GPT-6.1 Sol to simulate tool calls and return results.

\begin{figure}[!t]
    \centering
    \includegraphics[width=\linewidth]{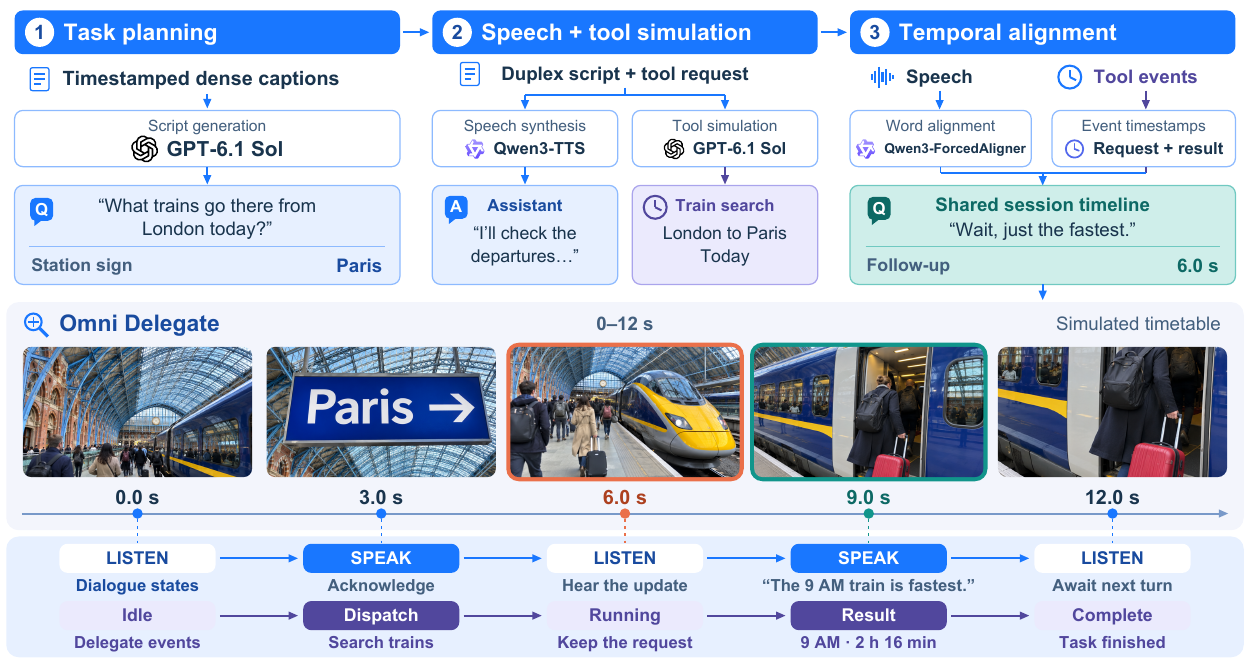}
    \caption{Omni Delegate data construction from timestamped dense captions, illustrated with a simulated timetable search.}
    \label{fig:omni-delegate}
\end{figure}

\textbf{Request timing and result availability.}
Alongside word onsets, we record when each request is sent and when its result arrives. A reply can use the result only after it arrives. In Figure~\ref{fig:omni-delegate}, a station sign identifies Paris as the destination, but the departure times require a timetable lookup. The search starts at 3.0\,s. At 6.0\,s, the assistant switches to LISTEN as the user asks for the fastest train. The original search continues because the route and date are unchanged. At 9.0\,s, the result arrives and the assistant returns to SPEAK.

\subsection{Training Data Composition}
\label{sec:training-data-composition}

The training data for \systemname{} comprise 11.43~million annotations.
We reuse 1.97~million from \vonemodel{}~\citep{zhao2026realtime} and add 9.46~million.
Table~\ref{tab:training-data} retains the nine categories from the previous report and groups video data by task (Figure~\ref{fig:training-data-overview}).

\begin{table}[!htbp]
\centering
\fontsize{8.4}{10.7}\selectfont
\caption{Training data composition. Counts refer to samples for the previous model and training annotations for the current model. The three categories in bold are reported separately for the first time.}
\label{tab:training-data}
\setlength{\tabcolsep}{3pt}
\renewcommand{\arraystretch}{1.10}
\begin{tabularx}{\linewidth}{@{}llcrrr>{\raggedright\arraybackslash}X@{}}
\toprule
\multirow{2}{*}{\textbf{Modality}} & \multirow{2}{*}{\textbf{Category}} &
\multicolumn{1}{c}{\textbf{\vonemodeltext{}}} & \multicolumn{3}{c}{\textbf{\modelnametext{}}} &
\multirow{2}{*}{\textbf{Role}} \\
\cmidrule(lr){3-3}\cmidrule(lr){4-6}
 & & \textbf{Samples} & \textbf{Reused} & \textbf{Added} & \textbf{Total} & \\
\midrule
\multirow{8}{*}{Video}
 & \textbf{Global and dense captioning} & -- & -- & 1,240k & 1,240k & Offline video description \\
 & General AV understanding & 936k & 874k & 2,755k & 3,629k & Offline audiovisual comprehension \\
 & Speech-in QA & 315k & 248k & 1,465k & 1,713k & Streaming video QA with spoken queries \\
 & \textbf{Streaming QA (text prompts)} & -- & -- & 1,104k & 1,104k & Streaming video QA with text queries \\
 & Visual-proactive duplex & 454k & 378k & 1,176k & 1,554k & Proactive responses to visual cues \\
 & Omni-proactive duplex & 201k & 155k & 110k & 265k & Proactive responses to audiovisual cues \\
 & \textbf{Omni Duplex} & -- & -- & 847k & 847k & Full-duplex audiovisual dialogue \\
 & Delegate & 95k & -- & 243k & 243k & Video tool calls and direct replies\\
\midrule
\multirow{4}{*}{Audio}
 & General audio understanding & 470k & 284k & -- & 284k & Offline audio comprehension \\
 & Spoken question answering & 205k & 32k & -- & 32k & Offline spoken question answering \\
 & Speech-only duplex & 100k & -- & 364k & 364k & Full-duplex spoken dialogue \\
 & Delegate & 90k & -- & 155k & 155k & Audio tool calls and direct replies \\
\midrule
\multicolumn{2}{@{}l}{\textbf{Total}} & \textbf{2,866k} & \textbf{1,971k} & \textbf{9,459k} & \textbf{11,430k} & \\
\bottomrule
\end{tabularx}
\end{table}

The additions include 2.75~million annotations for offline visual and audiovisual QA and 2.57~million for streaming QA with spoken questions (1,464,626) or text prompts (1,103,799).
Some examples recur across sources. Offline tasks account for 45.4\% of the annotations and streaming tasks for 54.6\%.
We use 500\,ms chunks for 2.90~million streaming annotations (Section~\ref{sec:duplex-latency}) and 1\,s chunks for the rest.
Of the 397,788 annotations in the two \emph{Delegate} rows, 127,380 include a tool or backend call (2,043 with video and 125,337 with audio only) and 270,408 contain no call.

%% file: realtime-venus-1.5/sections/5_system_design_and_implementation.tex
\section{System Design and Implementation}
\label{sec:system-design}

\subsection{System Overview}
\label{sec:system-overview}

\begin{figure}[!htbp]
    \centering
    \includegraphics[
        width=\linewidth,
        height=0.50\textheight,
        keepaspectratio
    ]{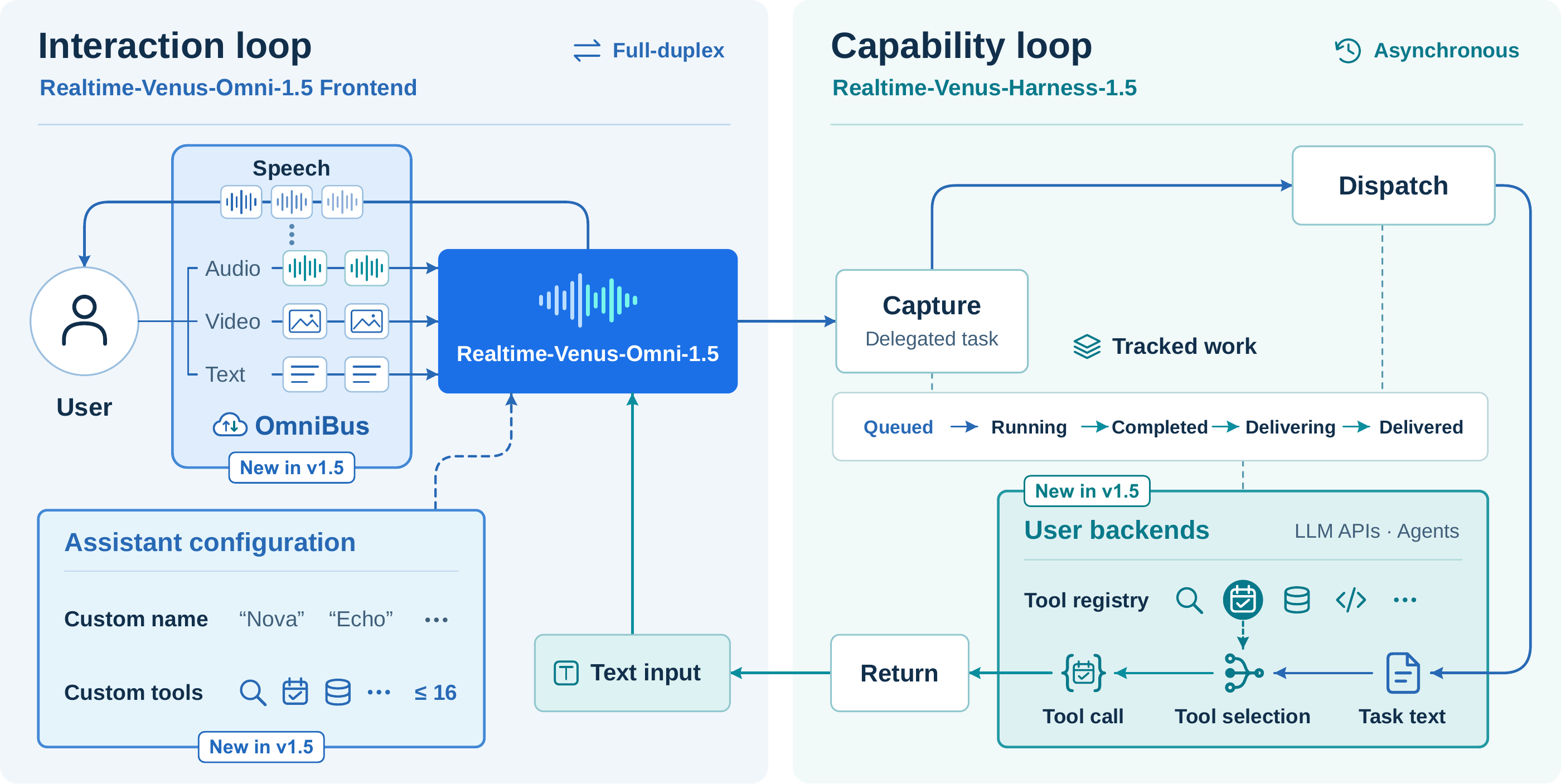}
    \caption{\systemname{} runtime: full-duplex interaction with asynchronous delegation. Compared with Realtime-Venus-Omni, \systemname{} introduces OmniBus for multimodal transport, assistant configuration for customization, and enhanced user backends for delegated task execution.}
    \label{fig:Venus-Realtime-overview}
\end{figure}

As shown in Figure~\ref{fig:Venus-Realtime-overview}, \systemname{} retains the dual-loop architecture of \vonesystemname{}~\citep{zhao2026realtime}. In the interaction loop, the frontend continuously processes audio and video streamed over OmniBus, manages turn-taking, and generates speech. In the capability loop, \harnessname{} asynchronously executes delegated tasks and returns replies to the originating session without interrupting the ongoing interaction.

For each chunk $k$ in session $\sigma$, the frontend updates its state $s_k$ and produces output $O_k$ according to
\begin{equation}
    (s_{k+1},O_k)
    = F(s_k,x_k,b_k;\eta_k),
    \label{eq:frontend-runtime}
\end{equation}
where $x_k=(u_k,v_k)$ represents the incoming audio and visual features, $b_k$ contains newly admitted backend replies, and $\eta_k$ records runtime feedback such as playback acknowledgments.

\subsection{Harness Design}
\label{sec:delegate-design}

Building on the asynchronous execution framework of \vonesystemname{}~\citep{zhao2026realtime}, \harnessname{} lets the frontend call tools directly or delegate tasks to a backend agent through a single interface.
Applications can also customize the assistant's identity and configure the frontend and backend tool registries independently (Figure~\ref{fig:Venus-Realtime-overview}).

\subsubsection{Unified Interface for Tool Calls and Delegation}
\label{sec:async-harness}

\textbf{Unified call representation.}
The frontend previously used the private \dtoken{<delegate>} span to send a natural-language instruction.
It now encodes both types of requests as JSON function calls within that span (Section~\ref{sec:stream-serialization}).
The harness uses \texttt{name} to look up the function's parameter schema and validates the \texttt{arguments} object against it.

\textbf{Direct tool execution.}
When \texttt{name} identifies a tool registered with the frontend, the harness passes the validated arguments directly to that tool's executor.
For example, to turn on the flashlight, the frontend sets \texttt{name} to \mbox{\texttt{set\_flashlight}} and the Boolean argument \texttt{enabled} to \texttt{true}.
Since the frontend has already selected the function and supplied its arguments, execution can begin without a separate round of backend inference.

\textbf{Delegation as a function call.}
For requests that require additional reasoning or access to tools available only to the backend, the frontend sets \texttt{name} to \mbox{\texttt{ask\_backend}}.
The \texttt{task} field of \texttt{arguments} describes the requested outcome in natural language.
The harness forwards this description and the permitted context from the request snapshot to the backend agent.
The agent decides how to carry out the task, including which tools to invoke and what arguments to supply.
Both paths return results asynchronously to the originating session as part of $b_k$ in Eq.~\ref{eq:frontend-runtime}.

\subsubsection{Personalization}
\label{sec:harness-personalization}

\systemname{} extends personalization across both loops of the runtime. At the frontend, users can configure the assistant's name and register tools that the model can invoke directly. At the backend, users can expose additional tools to the harness through a separate registry. This design allows applications to determine whether tool selection should occur within the conversational model or be delegated to an external backend.

\textbf{Frontend tool registration.}
The frontend supports the registration of up to 16 user-defined tools. Each tool is specified by a function name, a natural-language description, and an argument schema. At session setup, the model receives these specifications and uses them to select tools and build structured calls during interaction.

Let $\mathcal{T}_{\mathrm{F}}$ denote the frontend tool registry and $h_k$ the conversational context available at chunk $k$. When a tool invocation is required, the frontend generates
\begin{equation}
    (t_i,\alpha_i) = \pi_{\mathrm{F}}(h_k,\mathcal{T}_{\mathrm{F}}),
    \qquad
    t_i \in \mathcal{T}_{\mathrm{F}},
    \quad
    |\mathcal{T}_{\mathrm{F}}| \leq 16,
    \label{eq:frontend-tool-registration}
\end{equation}
where $t_i$ identifies the selected tool and $\alpha_i$ contains its arguments. The resulting call is serialized as a JSON object within the private delegation span and executed asynchronously. Direct access to tool specifications allows the frontend to ground arguments in the dialogue, request missing information, and coordinate tool invocation with ongoing speech.

\textbf{Backend tool registration.}
Users can also register tools with an external backend, such as an LLM-based service or an agent. In this setting, the frontend expresses the task as a natural-language objective $q_i$. The backend interprets the delegated task, selects an appropriate tool from its own registry $\mathcal{T}_{\mathrm{B}}$, and converts the task description into a structured invocation:
\begin{equation}
    (t_i,\alpha_i) =
    \pi_{\mathrm{B}}(q_i,z_i,\mathcal{T}_{\mathrm{B}}),
    \qquad
    t_i \in \mathcal{T}_{\mathrm{B}},
    \quad
    \alpha_i \in \mathcal{A}_{t_i},
    \label{eq:harness-routing}
\end{equation}
where $z_i$ contains the permitted task context and $\mathcal{A}_{t_i}$ denotes the valid argument space of tool $t_i$. The backend validates and executes the selected invocation, then returns the result through the shared delivery mechanism. Backend registration allows applications to integrate specialized capabilities, ranging from visual table reasoning~\citep{jiang2026think} to image manipulation detection and localization~\citep{qu2026textshield,zhu2025mesoscopic}, without introducing additional tool specifications into the frontend context.

\textbf{Customizable assistant identity.}
In addition to functional personalization, \systemname{} allows users to register a custom assistant name at the frontend. The configured name becomes part of the conversational context, enabling the assistant to recognize how it is addressed and maintain a consistent identity throughout the interaction. For example, a user may configure the assistant as \emph{Nova} or \emph{Echo} while retaining the same underlying model and execution framework.

\FloatBarrier

\subsection{OmniBus Transport Design}
\label{sec:omnibus}
\label{sec:omnibus-transport}

\begin{figure}[!htbp]
    \centering
    \includegraphics[width=\linewidth]{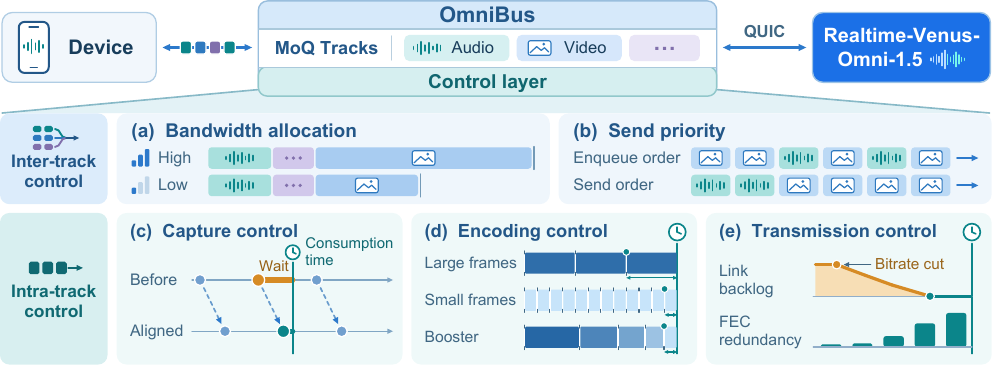}
    \caption{Architecture of OmniBus for unified multimodal transport.}
    \label{fig:omnibus-delivery}
\end{figure}

OmniBus transmits multimodal data between the user device and \systemname{}. It supports real-time interaction under varying network conditions. Figure~\ref{fig:omnibus-delivery} illustrates the design.

\textbf{Unified multimodal transport protocol.}
Instead of the conventional Real-time Transport Protocol (RTP)~\citep{schulzrinne2003rtp}, OmniBus uses Media over QUIC (MoQ)~\citep{nandakumar2026moqt} to maintain multimodal tracks in one bidirectional session. A shared control layer operates at the inter-track and intra-track levels. The underlying QUIC protocol supports low-latency connection establishment and connection migration~\citep{iyengar2021quic}.

\textbf{Inter-track control.}
OmniBus allocates bandwidth per track and schedules packets by track priority. In our design, it first reserves bandwidth for audio and other essential data, then assigns the remainder to video (Figure~\ref{fig:omnibus-delivery}a). As bandwidth falls, the video bitrate decreases while the audio bitrate remains nearly constant. OmniBus also sends audio packets ahead of video packets (Figure~\ref{fig:omnibus-delivery}b).

\textbf{Intra-track control.}
OmniBus bypasses jitter buffers on all tracks to avoid unnecessary delay. It also adapts to each track's timing requirements. For example, the video track continuously uploads frames. However, \systemname{} does not consume every frame on arrival.
It waits until consumption time~$t_k$ to sample the last frame received and compute~$v_k$.
Frame consumption is thus periodic and sparse.
Based on this pattern, OmniBus controls capture, encoding, and transmission to minimize the sampled frame's latency and maximize its visual quality.

\begin{itemize}[label={\textbullet},leftmargin=1.4em,itemsep=2pt,topsep=0pt,partopsep=0pt,parsep=0pt]
\item \textbf{Phase-aligned capture.}
A frame that arrives early may sit idle until consumption time~$t_k$. Figure~\ref{fig:omnibus-delivery}c shows this gap in yellow. OmniBus feeds the wait time back to the user device. It estimates the phase offset from this feedback and advances or delays capture to reduce the wait.

\item \textbf{Booster encoding.}
A larger frame size preserves detail but increases transmission time. Smaller frames arrive sooner but may lose detail (Figure~\ref{fig:omnibus-delivery}d). To balance quality and latency, OmniBus predicts which frame \systemname{} will sample at consumption time~$t_k$ and designates it as the target frame.
Index frames after each target by capture order $j$. Let $d_j$ be the time to the next capture and $L_j$ the bit budget. The \emph{booster factor}~$\rho$ satisfies
\begin{equation}
    \rho = \frac{d_{j+1}}{d_j} = \frac{L_{j+1}}{L_j}, \qquad 0 < \rho \leq 1.
    \label{eq:omnibus-booster}
\end{equation}
For $\rho<1$, larger reference frames help later frames maintain visual quality with fewer bits.

\item \textbf{Consumption-aware transmission.}
The wait before $t_k$ leaves time to retransmit early reference frames. OmniBus thus uses less forward error correction (FEC) for them but increases FEC as the target frame approaches. Similarly, OmniBus can lower the bitrate for earlier frames to drain the link backlog before sending the target frame, reducing its queuing delay (Figure~\ref{fig:omnibus-delivery}e).
\end{itemize}

\FloatBarrier

%% file: realtime-venus-1.5/sections/6_experimental_evaluation.tex
\section{Evaluation and Results}
\label{sec:experiments}

\begingroup
\clubpenalty=10000
\widowpenalty=10000
We report model-side and end-to-end latency, followed by video, audio, full-duplex, and training-efficiency results.
See Appendices~\ref{app:eval-metrics} and~\ref{app:eval-settings} for benchmarks, metrics, and \mbox{evaluation settings}.

\subsection{Latency Results}
\label{sec:latency-results}

\textbf{Model-side turn-taking latency.}
On successful smooth turns in Full-Duplex-Bench~v1, we measure the interval from the end of user speech to the onset of the spoken reply. Mean turn-taking latency falls from 1.87\,s for \vonemodel{} to 0.82\,s for \systemname{}, a 56.1\% reduction (Figure~\ref{fig:fdb-v1-model-latency}). At 0.82\,s, \systemname{} has the lowest mean turn-taking latency among the omni-modal models evaluated on Full-Duplex-Bench~v1.

\begin{figure}[!htbp]
\centering
\includegraphics[width=\linewidth]{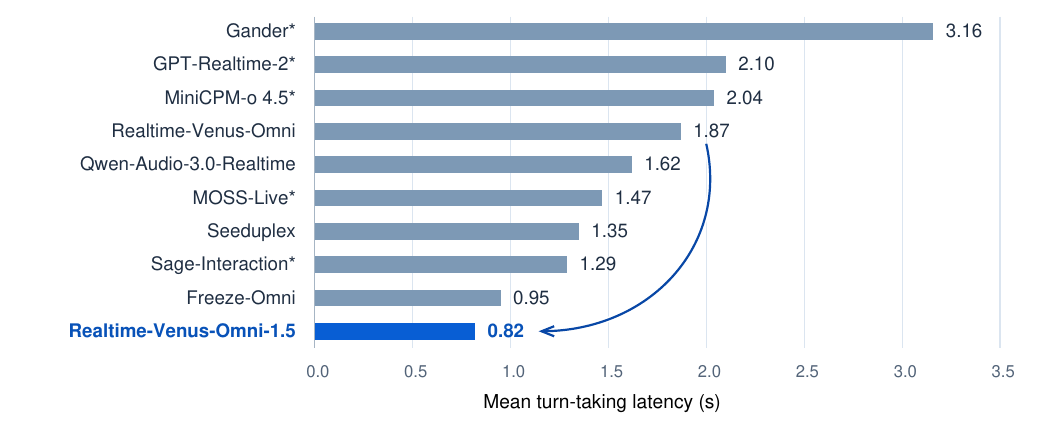}
\caption[Mean turn-taking latency on Full-Duplex-Bench~v1]{Mean turn-taking latency on successful smooth turns in Full-Duplex-Bench~v1. Lower is better. Asterisks indicate results from Sage-Interaction~\citep{xu2026sageinteraction}; all other results were measured in this work.}
\label{fig:fdb-v1-model-latency}
\end{figure}

\phantomsection\label{sec:omnilab}
\textbf{End-to-end latency evaluation.}
We built the OmniLab testbed to measure the interval from the end of a spoken question to the onset of the reply at the user device (see Figure~\ref{fig:omnilab-testbed} in the appendix for the physical setup). External microphones record the question and reply on a shared time base (Figure~\ref{fig:omnilab-principle}). We replay the same 100 StreamingBench samples~\citep{lin2024streaming} for \systemname{} and Doubao~\citep{bytedancedoubao}, alternating between a vivo V2602A and a nubia NX888J. We include Doubao because its publicly available mobile app supports real-time audiovisual interaction and can be evaluated through its user interface. We exclude timeouts, missing replies, and trials without a detectable reply onset.
Under the same replay protocol, \systemname{} achieves mean end-to-end response latency comparable to Doubao (1.824\,s vs. 1.802\,s).

\begin{figure}[!ht]
    \centering
    \includegraphics[width=0.86\linewidth]{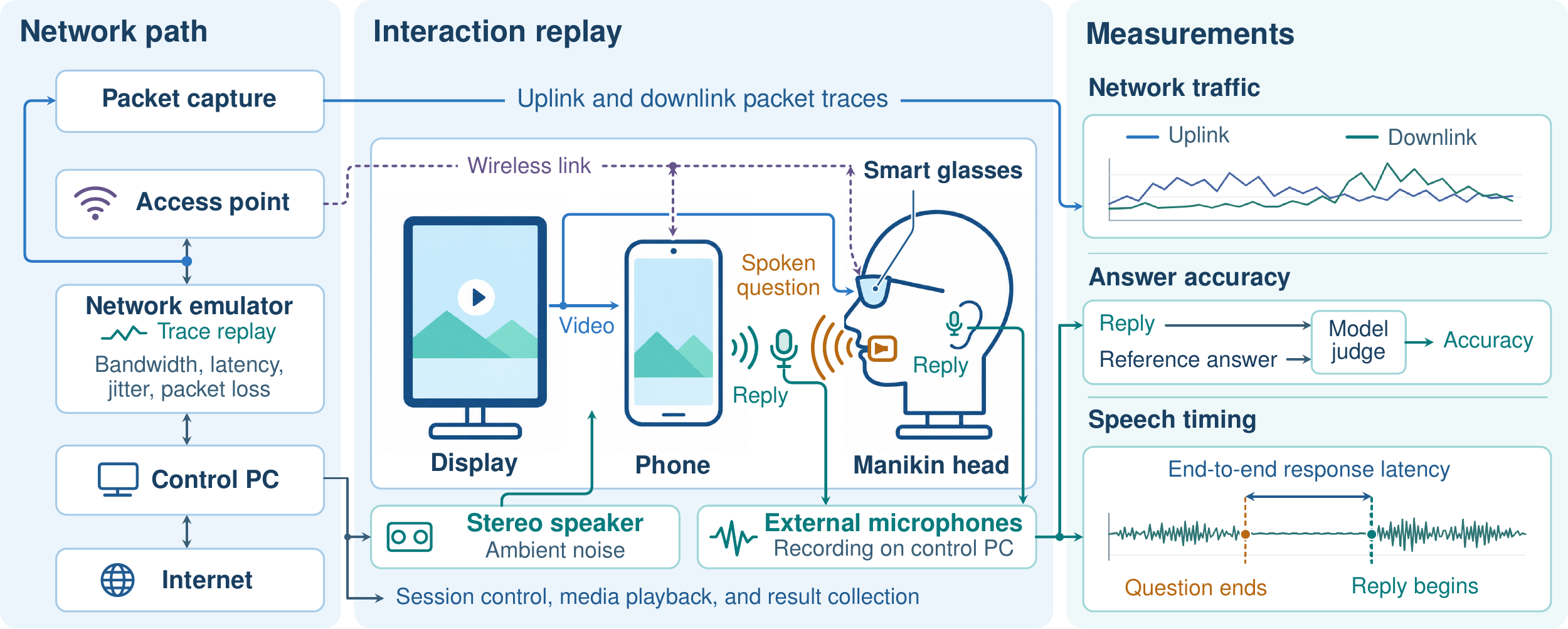}
    \caption{OmniLab measurement workflow.}
    \label{fig:omnilab-principle}
\end{figure}

\begingroup

End-to-end response latency depends in part on how quickly audiovisual inputs reach the model. We conduct a separate experiment to evaluate our transport optimizations.
Table~\ref{tab:omnibus-transport} compares OmniBus with
WebRTC~\citep{alvestrand2021webrtc} and vanilla
MoQ~\citep{nandakumar2026moqt}. For a fair comparison, we also bypass jitter buffers on both audio and video tracks when evaluating the two baselines.
Across four network profiles, OmniBus ($\rho=1$) lowers video AoI by 5.8--19.2\% relative to WebRTC and achieves the highest PSNR in three profiles. Setting $\rho=0.5357$ further reduces video AoI by 37.6--70.5\% relative to $\rho=1$, with a 4.87--10.96\,dB reduction in PSNR. This setting yields the lowest video and audio AoI and keeps mean audio--video skew below 28\,ms in all four profiles.

\begin{table}[!htb]
\VenusRealtimeEvalSetup
\renewcommand{\arraystretch}{1.2}
\caption{Mean video and audio AoI, audio--video (A/V) skew, and video PSNR by network profile.}
\label{tab:omnibus-transport}
\setlength{\tabcolsep}{2pt}
\begin{tabular*}{\linewidth}{@{\extracolsep{\fill}}lcccc lrrrr@{}}
\toprule
\multirow{2}{*}{\textbf{Profile}} & \textbf{Up/down} & \textbf{RTT} & \textbf{Jitter} & \textbf{Loss} & \multirow{2}{*}{\textbf{Method}} & \textbf{Video AoI} & \textbf{Audio AoI} & \textbf{A/V skew} & \textbf{PSNR}\\
 & (Mbps) & (ms) & (ms) & (\%) & & (ms) $\downarrow$ & (ms) $\downarrow$ & (ms) $\downarrow$ & (dB) $\uparrow$\\
\midrule
\multirow{4}{*}{\textbf{Ideal}}
& \multirow{4}{*}{10.00 / 10.00}
& \multirow{4}{*}{0}
& \multirow{4}{*}{0}
& \multirow{4}{*}{0}
& WebRTC
& 111.19 & 16.18 & 95.01 & \underline{64.626} \\
& & & & & Vanilla MoQ
& 173.75 & 11.98 & 161.77 & 64.562 \\
& & & & & OmniBus ($\rho=1$)
& \underline{102.22} & \underline{11.01}
& \underline{91.21} & \textbf{65.065} \\
& & & & & OmniBus ($\rho=0.5357$)
& \textbf{30.13} & \textbf{9.49}
& \textbf{20.66} & 54.103 \\
\midrule

\multirow{4}{*}{\textbf{Normal}}
& \multirow{4}{*}{3.15 / 4.50}
& \multirow{4}{*}{60}
& \multirow{4}{*}{15}
& \multirow{4}{*}{0.1}
& WebRTC
& 198.34 & 68.21 & 130.13 & 51.281 \\
& & & & & Vanilla MoQ
& 194.43 & 101.80 & \underline{92.63}
& \underline{51.486} \\
& & & & & OmniBus ($\rho=1$)
& \underline{160.19} & \underline{66.79}
& 93.41 & \textbf{53.440} \\
& & & & & OmniBus ($\rho=0.5357$)
& \textbf{67.60} & \textbf{49.30}
& \textbf{18.74} & 44.662 \\
\midrule

\multirow{4}{*}{\textbf{Bad}}
& \multirow{4}{*}{1.54 / 2.20}
& \multirow{4}{*}{90}
& \multirow{4}{*}{30}
& \multirow{4}{*}{1}
& WebRTC
& 204.23 & \underline{98.52} & 105.72 & 42.582 \\
& & & & & Vanilla MoQ
& 194.07 & 118.49 & \underline{76.49}
& \underline{44.112} \\
& & & & & OmniBus ($\rho=1$)
& \underline{192.47} & 105.96
& 86.74 & \textbf{45.659} \\
& & & & & OmniBus ($\rho=0.5357$)
& \textbf{100.15} & \textbf{77.00}
& \textbf{23.55} & 38.951 \\
\midrule

\multirow{4}{*}{\textbf{Very Bad}}
& \multirow{4}{*}{0.70 / 1.00}
& \multirow{4}{*}{140}
& \multirow{4}{*}{50}
& \multirow{4}{*}{2}
& WebRTC
& 271.87 & \underline{141.55}
& 130.32 & \textbf{37.102} \\
& & & & & Vanilla MoQ
& \underline{242.81} & 148.65
& \underline{94.87} & 34.355 \\
& & & & & OmniBus ($\rho=1$)
& 246.33 & 150.18 & 96.59
& \underline{37.094} \\
& & & & & OmniBus ($\rho=0.5357$)
& \textbf{153.75} & \textbf{126.29}
& \textbf{27.87} & 32.225 \\
\bottomrule
\end{tabular*}
\VenusRealtimeEvalNote{Up/down denotes uplink and downlink rates. RTT is the base round-trip time. Jitter and loss apply per direction.}
\end{table}
\endgroup

\FloatBarrier

\subsection{Omni Results}

\textbf{Streaming and offline video understanding.} Table~\ref{tab:eval_video_summary} compares \systemname{} with its predecessor, \vonemodel{}~\citep{zhao2026realtime}, and other online models across eight video benchmarks.
We include offline models for reference. Under the standard evaluation settings, \systemname{} ranks first among the online models in Table~\ref{tab:eval_video_summary} on seven of eight benchmarks.
It leads on all four offline benchmarks and on three of the four streaming benchmarks, placing third on ProactiveVideoQA.
Compared with \vonemodel{}, it improves on all eight benchmarks, with gains of 1.0--6.2 points on streaming benchmarks and 0.7--2.5 points on offline benchmarks.

\begin{table}[!htbp]
\VenusRealtimeEvalSetup
\caption{Video understanding on streaming and offline benchmarks (0--100, higher is better).}
\label{tab:eval_video_summary}
\fontsize{8.8}{10.7}\selectfont
\setlength{\tabcolsep}{0pt}
\renewcommand{\arraystretch}{1.15}
\newcommand{\vxHd}[1]{{\fontsize{7.7}{9.3}\selectfont\bfseries\parbox[c][19pt][c]{\linewidth}{\centering #1}}}
\newcommand{\vxSep}{\kern2.5pt\textcolor{black!78}{\textbar}\kern2.5pt}
\newcommand{\vxMark}{\textsuperscript{\textdagger}}
\begin{tabular}{@{}>{\raggedright\arraybackslash}p{103pt}>{\centering\arraybackslash}p{22pt}>{\centering\arraybackslash}p{61pt}>{\centering\arraybackslash}p{49pt}>{\centering\arraybackslash}p{41pt}>{\centering\arraybackslash}p{36pt}>{\centering\arraybackslash}p{44pt}>{\centering\arraybackslash}p{43pt}>{\centering\arraybackslash}p{39pt}>{\centering\arraybackslash}p{34pt}@{}}
\toprule
\multirow{2}{*}[-5.8pt]{\textbf{Model}} & \multirow{2}{*}[-5.8pt]{\textbf{Size}}
& \multicolumn{4}{c}{\textbf{Streaming benchmarks}} & \multicolumn{4}{c}{\textbf{Offline benchmarks}} \\
\cmidrule(l{1.5pt}r{2.5pt}){3-6}\cmidrule(l{2.5pt}){7-10}
& & \vxHd{StreamingBench\vxMark} & \vxHd{OVO-Bench\vxMark}
& \vxHd{Proactive\\VideoQA} & \vxHd{OmniPro} & \vxHd{WorldSense} & \vxHd{Daily-Omni} & \vxHd{OmniVideo\\Bench} & \vxHd{LVOmni\\Bench} \\
\midrule
\multicolumn{10}{@{}l}{\color{black!68}\itshape Offline models:} \\[0.8pt]
InternVL3.5 & 8B & 60.8\vxSep{}66.9 & 53.8\vxSep{}54.6 & 39.7 & 12.1 & 39.2 & 53.4 & 35.7 & 38.1 \\
Qwen3-VL & 8B & 53.5\vxSep{}66.9 & 49.8\vxSep{}55.5 & 43.0 & 19.5 & 44.0 & 45.6 & 30.7 & 30.2 \\
Qwen3.5 & 9B & 57.0\vxSep{}69.6 & 55.0\vxSep{}58.6 & 47.8 & 22.7 & 45.5 & 47.5 & 31.1 & 32.1 \\
MOSS-VL & 11B & 62.0\vxSep{}68.4 & 56.3\vxSep{}57.2 & 45.8 & 20.8 & 44.2 & 58.3 & 31.6 & 32.6 \\
Qwen2.5-Omni & 7B & 55.3\vxSep{}66.0 & 52.4\vxSep{}53.5 & 39.8 & 20.1 & 45.1 & 59.9 & 30.1 & 34.9 \\
video-SALMONN~2+ & 7B & 59.9\vxSep{}66.6 & 46.8\vxSep{}48.5 & 41.6 & 22.1 & 49.8 & 66.1 & 35.8 & 38.7 \\
AV-Flamingo & 7B & 58.5\vxSep{}63.5 & 51.5\vxSep{}54.6 & 34.0 & 18.6 & 53.2 & 69.4 & 39.9 & 38.0 \\
Qwen3-Omni & 30B & 64.3\vxSep{}72.2 & 61.4\vxSep{}62.5 & 48.4 & 22.6 & 49.6 & 72.6 & 38.4 & 39.7 \\
Qwen3.8-Omni-Flash & -- & 78.6\vxSep{}81.0 & 68.9\vxSep{}68.0 & 56.5 & 54.0 & 65.9 & 81.9 & 60.6 & 56.8 \\
Gemini 3.8 Flash & -- & 83.6\vxSep{}85.5 & 71.3\vxSep{}71.4 & 55.3 & 58.6 & 67.5 & 83.0 & 63.9 & 63.1 \\
\midrule
\multicolumn{10}{@{}l}{\color{black!68}\itshape Online models:} \\[0.8pt]
LiveStar & 8B & 60.2\vxSep{}61.2 & 38.0\vxSep{}39.7 & 25.1 & 8.3 & 36.1 & 44.7 & 29.3 & 32.5 \\
MMDuet2 & 3B & 58.1\vxSep{}63.0 & 47.6\vxSep{}51.5 & 33.5 & 7.6 & 36.9 & 50.6 & 30.4 & 32.1 \\
JoyAI-VL-Interaction & 8B & 63.3\vxSep{}67.3 & 56.7\vxSep{}57.4 & 43.5 & 18.2 & 43.0 & 54.1 & 36.7 & 36.3 \\
VideoChat3 & 4B & 62.1\vxSep{}65.4 & 52.4\vxSep{}55.8 & 44.9 & 17.5 & 44.3 & 56.7 & 35.8 & 35.2 \\
ALIVE & 8B & 64.8\vxSep{}68.9 & 62.3\vxSep{}62.7 & 40.4 & 18.4 & 43.5 & 54.2 & 31.3 & 34.7 \\
MOSS-VL-Realtime & 11B & 67.7\vxSep{}69.6 & 57.2\vxSep{}58.8 & 39.7 & 17.2 & 41.3 & 55.1 & 31.1 & 33.2 \\
MiniCPM-o~4.5 & 9B & 67.9\vxSep{}72.0 & 60.7\vxSep{}61.4 & \textbf{48.1} & 25.6 & \underline{54.2} & 79.4 & 37.7 & 36.7 \\
Sage-Interaction & 9B & 68.0\vxSep{}72.3 & 60.8\vxSep{}62.0 & \underline{46.8} & \underline{29.6} & 50.1 & 77.4 & 38.3 & \underline{39.9} \\
\cmidrule[0.35pt]{1-10}
\vonemodeltext{} & 9B & \underline{70.2}\vxSep{}\underline{73.8} & \underline{64.7}\vxSep{}\underline{63.7} & 45.5 & 29.0 & 54.0 & \underline{81.3} & \underline{39.2} & 38.9 \\
\rowcolor{blue!5}
\textbf{\modelnametext{}} & 9B & \textbf{72.1}\vxSep{}\textbf{75.4} & \textbf{66.8}\vxSep{}\textbf{65.7} & 46.5 & \textbf{35.2} & \textbf{56.5} & \textbf{82.0} & \textbf{41.0} & \textbf{40.3} \\
\bottomrule
\end{tabular}
\par\vspace{3pt}
\begin{minipage}{\linewidth}
\fontsize{8}{10}\selectfont\raggedright
\vxMark\,In each pair \emph{A}\vxSep{}\emph{B}, \emph{A} denotes the score with the standard context and \emph{B} the score with the 16\,s sliding window.\par
\vspace{2pt}
\textit{Notes.} \textbf{Bold} and \underline{underlined} scores mark the best and second-best results among online models for each benchmark and context window.
\end{minipage}
\end{table}

\FloatBarrier
\textbf{Effect of the context window.}
All 10 online models in Table~\ref{tab:eval_video_summary} score higher on StreamingBench with the 16\,s window.
\systemname{} gains 3.3 points (72.1 to 75.4) and retains first place.
On OVO-Bench, eight of the ten online models improve, while both \vonemodel{} and \systemname{} score lower.
\systemname{} remains first among online models despite a 1.1-point drop from 66.8 to 65.7.
With either context window, \systemname{} outperforms \vonemodel{} on both benchmarks.

\begin{samepage}
\textbf{Online video interaction.}
\systemname{} outperforms its predecessor on all five benchmarks in Table~\ref{tab:eval-online-interaction}. It ranks first overall on InteractionBench and ViSpeak and leads open-source models on OmniMMI-PA and both the text and speech settings of Omni-Life. On OmniMMI-PA, where alerts must fall within annotated event intervals, recall rises from 40\% to 72\%.
The number of missed events falls by more than half (120 to 56), while false alarms remain nearly unchanged (289 to 281). This pattern is consistent with the emphasis on alert timing during training. We use adjacent frames to align each alert with the first 500\,ms boundary at which the user's condition holds, and Duplex-STL supervises every switch from listening to speaking. Omni-Life requires a correct, timely response to each target event and silence at all other times.
Overall FC rises by 10.75 percentage points with spoken instructions and 3.50 with written ones, narrowing the gap from 11.0 to 3.75 points.
The larger gain with speech suggests that the model more reliably links spoken requests to later events in the video.

\end{samepage}

\begin{table}[!htbp]
\VenusRealtimeEvalSetup
\caption{Results on online video interaction benchmarks. Higher is better for all metrics.}
\label{tab:eval-online-interaction}
\setlength{\tabcolsep}{2pt}
\begin{tabularx}{\linewidth}{@{}>{\raggedright\arraybackslash}p{118pt}>{\centering\arraybackslash}p{20pt}>{\centering\arraybackslash}p{68pt}>{\centering\arraybackslash}p{55pt}*{3}{>{\centering\arraybackslash}X}>{\centering\arraybackslash}p{59pt}@{}}
\toprule
\multirow{2}{*}[-2pt]{\textbf{Model}} & \multirow{2}{*}[-2pt]{\textbf{Size}}
& \VenusRealtimeEvalHead{InteractionBench} & \VenusRealtimeEvalHead{OmniInteract}
& \multicolumn{2}{c}{\VenusRealtimeEvalHead{Omni-Life (0--100)}}
& \VenusRealtimeEvalHead{ViSpeak} & \VenusRealtimeEvalHead{OmniMMI-PA} \\
\cmidrule(lr){5-6}
& & \VenusRealtimeEvalHead{Overall (0--100)} & \VenusRealtimeEvalHead{IA-QTF1 (0--1)}
& \VenusRealtimeEvalHead{Text} & \VenusRealtimeEvalHead{Speech}
& \VenusRealtimeEvalHead{Mean (0--5)} & \VenusRealtimeEvalHead{F1 (0--100)} \\
\midrule
\multicolumn{8}{@{}l}{\color{black!60}\itshape Closed-source models} \\[1pt]
SeedRealtime & -- & -- & 0.303 & 35.50 & 33.00 & 0.4164 & 60.58 \\
Qwen3.8-Omni-Flash-Realtime & -- & 29.5 & 0.368 & 25.25 & 6.00 & 1.3400 & 1.65 \\
Gemini 4 Live & -- & 31.2 & 0.413 & 19.00 & 3.75 & 2.2657 & 27.04 \\
MOSS-Live 1.1 & -- & 28.1 & 0.438 & 33.50 & 2.50 & 0.6033 & 54.67 \\
GPT-Realtime-2 & -- & 32.1 & 0.252 & 23.00 & 9.25 & 2.0200 & 12.32 \\
\midrule
\multicolumn{8}{@{}l}{\color{black!60}\itshape Open-source models} \\[1pt]
MiniCPM-o~4.5 & 9B & 23.4 & \textbf{0.376} & \underline{27.75} & 6.25 & 0.8633 & 16.47 \\
JoyAI-VL-Interaction & 8B & 17.3 & -- & 0.00 & -- & 1.5692 & 1.84 \\
MOSS-VL-Realtime & 11B & 28.3 & -- & 26.75 & -- & 1.2042 & \underline{44.78} \\
ALIVE & 8B & \underline{37.8} & -- & 27.25 & -- & 0.6850 & 41.69 \\
Sage-Interaction & 9B & 30.3 & 0.147 & 26.25 & \underline{18.00} & \underline{1.9483} & 40.24 \\
\midrule
\vonemodeltext{} & 9B & 27.7 & 0.228 & 25.25 & 14.25 & 0.8718 & 28.12 \\
\rowcolor{blue!5}
\textbf{\modelnametext{}} & 9B & \textbf{45.1} & \underline{0.266} & \textbf{28.75} & \textbf{25.00} & \textbf{2.8083} & \textbf{46.08} \\
\bottomrule
\end{tabularx}
\VenusRealtimeEvalNote{For each metric, \textbf{bold} and \underline{underlined} scores rank first and second among open-source models only. Dashes indicate unavailable results. Omni-Life reports Overall FC (\%) across all 400 scenarios,
including 297 requiring intervention and 103 requiring silence.}
\end{table}

\FloatBarrier

\textbf{Memory effectiveness and efficiency.}
We evaluate OmniStream Memory on two complementary benchmarks. InteractionBench assesses response accuracy, timing, and silence compliance during full-duplex interaction, while OmniVideoBench evaluates the retention of audio-visual evidence through question answering after a single streaming pass over each video. Within each benchmark, we fix the model checkpoint and match the per-layer KV budgets for each media modality across memory policies. We compare OmniStream Memory with a first-in, first-out (FIFO) baseline under a fixed KV budget equivalent to 12 seconds of uncompressed input. FIFO retains the most recent 12 seconds, while OmniStream Memory keeps the most recent 6 seconds in full and divides the remaining budget equally between short-term and long-term memory. To assess recall of earlier events, we report accuracy on the 156 Long-term Visual Memory (LVM) questions in InteractionBench. On OmniVideoBench, we define two overlapping subsets, Early Visual (527 questions) and Early Audio (655 questions). A question qualifies for a subset if all annotated evidence in the corresponding modality occurs at least 19 seconds before the end of the video, well outside the FIFO window.

\begin{table}[!htb]
\VenusRealtimeEvalSetup
\caption{Effect of OmniStream Memory under matched KV budgets equivalent to 12 seconds of input.}
\label{tab:eval-video-memory}
\begin{tabular*}{\linewidth}{@{\extracolsep{\fill}}lccccc@{\hspace{12pt}}ccc@{}}
\toprule
& \multicolumn{5}{c}{\VenusRealtimeEvalHead{InteractionBench}} & \multicolumn{3}{c}{\VenusRealtimeEvalHead{OmniVideoBench}} \\
\cmidrule(lr){2-6}\cmidrule(l){7-9}
\VenusRealtimeEvalHead{Cache policy} & \VenusRealtimeEvalHead{Overall} & \VenusRealtimeEvalHead{Acc} & \VenusRealtimeEvalHead{TA} & \VenusRealtimeEvalHead{SC} & \VenusRealtimeEvalHead{LVM} & \VenusRealtimeEvalHead{All} & \VenusRealtimeEvalHead{Early Audio} & \VenusRealtimeEvalHead{Early Visual} \\
\midrule
FIFO & 44.6 &52.9 & \textbf{55.2} & 51.3 & 46.8 & 32.8 & 31.3 & 32.8\\
OmniStream Memory & \textbf{45.9} & \textbf{55.0} & 54.7 & \textbf{53.8} & \textbf{69.9} & \textbf{35.3} & \textbf{35.3} & \textbf{35.5}\\
\bottomrule
\end{tabular*}
\VenusRealtimeEvalNote{LVM reports accuracy on the 156 long-term visual memory questions. For OmniVideoBench, we report accuracy on all 1,000 questions and on two overlapping subsets, Early Audio (655) and Early Visual (527). In each subset, all annotated evidence in the relevant modality occurs at least 19\,s before the end of the video.}
\end{table}

\FloatBarrier

Compared with FIFO, OmniStream Memory raises the overall score on the full InteractionBench set from 44.6 to 45.9 (Table~\ref{tab:eval-video-memory}).
The largest gain is in long-term visual memory accuracy (46.8\% to 69.9\%), while timing accuracy drops slightly (55.2\% to 54.7\%).
On OmniVideoBench, accuracy rises from~32.8\%~to~35.3\%.

\FloatBarrier
Table~\ref{tab:memory-efficiency} compares five cache policies on retrospective InteractionBench questions. Under the same 12\,s visual KV budget, FIFO retains the latest 12\,s, while the other policies reserve 6\,s for earlier observations. OmniStream Memory selects tokens during the forward pass using attention weights, avoiding retrieval at query time. It ties for first overall (81.1) and leads on LVM (69.9\%) at 6.0\% higher mean latency than FIFO. Relative to \vonemodel{}'s memory policy, it answers 12 more of 156 LVM questions correctly and cuts mean latency by 52.3\% and P95 latency by 66.6\%.

\begin{table}[!htb]
\VenusRealtimeEvalSetup
\caption{Retrospective question answering on InteractionBench and per-chunk latency on its LVM subset.}
\label{tab:memory-efficiency}
\renewcommand{\arraystretch}{1.2}
\newcommand{\memOverhead}[1]{\makebox[3.2em][l]{$#1$}}
\begin{tabularx}{\linewidth}{@{}>{\raggedright\arraybackslash}X *{5}{>{\centering\arraybackslash}p{35pt}} *{2}{>{\centering\arraybackslash}p{37pt}} >{\centering\arraybackslash}p{57pt}@{}}
\toprule
& \multicolumn{5}{c}{\VenusRealtimeEvalHead{Interaction quality $\uparrow$}} & \multicolumn{2}{c}{\VenusRealtimeEvalHead{ms/chunk $\downarrow$}} & \\
\cmidrule(lr){2-6}\cmidrule(lr){7-8}
\VenusRealtimeEvalHead{Memory policy} & Overall & Acc & TA & SC & LVM & Mean & P95 & Overhead (\%) \\
\midrule
FIFO & 75.7 & 61.7 & 92.9 & 94.8 & 46.8 & 174.7 & 179.4 & Ref. \\
\hline
Uniform sampling & 75.6 & 61.7 & 93.5 & 93.9 & 49.4 & \textbf{171.9}	& \textbf{175.9} & \memOverhead{-1.6} \\
OmniMem & \textbf{81.1} & 71.8 & \textbf{93.7} & 94.9 & 65.4 & 263.6 & 271.5 & \memOverhead{+50.9} \\
\vonemodeltext{} memory & 79.5 & 70.2 & 92.9 & 93.9 & 62.2 & 387.9 & 568.5 & \memOverhead{+122.1} \\
OmniStream Memory & \textbf{81.1} & \textbf{73.7} & 91.1 & \textbf{95.4} & \textbf{69.9} & 185.2 & 189.7 & \memOverhead{+6.0} \\
\bottomrule
\end{tabularx}
\VenusRealtimeEvalNote{Scores cover all 316 retrospective questions (Type A) in InteractionBench. Each policy has 1,536 active visual KV slots per layer on average. OmniMem~\citep{sun2026omnimem} varies the allocation across layers using AVBA. After warm-up, we replay 46,455 chunks from 152 videos covering all 156 LVM questions on eight NVIDIA A100 GPUs, keeping each question on the same GPU across policies. Overhead is relative to FIFO.}
\end{table}

\FloatBarrier

\subsection{Audio Results}

\textbf{Audio understanding.} Table~\ref{tab:eval-audio-understanding} compares \systemname{} with its predecessor and eight other audio and multimodal models~\citep{tongyi2025funaudiochat,openbmb2025minicpmo26,li2025baichuanomni15,ding2025kimi,xiaomi2025mimoaudio,wu2025stepaudio2}. \systemname{} ranks first on MMAR (66.8\%) and second on MMAU (77.0\%) and MMAU-Pro (61.5\%), trailing Qwen3-Omni and \vonemodel{} by 0.5 percentage points on the latter two benchmarks, respectively. On MMSU, it matches MiniCPM-o 4.5 (65.8\%) but trails Qwen3-Omni and Fun-Audio-Chat.

\begin{table}[!htb]
\VenusRealtimeEvalSetup
\renewcommand{\arraystretch}{1.2}
\centering
\caption{Audio understanding accuracy (\%). Higher is better for all benchmarks.}
\label{tab:eval-audio-understanding}
\setlength{\tabcolsep}{2pt}

\begin{tabularx}{\linewidth}{@{}>{\raggedright\arraybackslash}p{110pt}>{\centering\arraybackslash}p{40pt}*{4}{>{\centering\arraybackslash}X}@{}}
\toprule
\textbf{Model} & \VenusRealtimeEvalHead{Size} & \VenusRealtimeEvalHead{MMAU~$\uparrow$} & \VenusRealtimeEvalHead{MMAU-Pro~$\uparrow$} & \VenusRealtimeEvalHead{MMAR~$\uparrow$} & \VenusRealtimeEvalHead{MMSU~$\uparrow$} \\
\midrule
Fun-Audio-Chat & 8B & \VenusRealtimeEvalNum{76.6}{0} & \VenusRealtimeEvalNum{58.0}{0} & 40.7 & \underline{67.8} \\
MiniCPM-o 2.6 & 7B & \VenusRealtimeEvalNum{65.2}{0} & \VenusRealtimeEvalNum{40.5}{0} & 48.6 & 56.5 \\
Baichuan-Omni-1.5 & 7B & \VenusRealtimeEvalNum{65.6}{0} & \VenusRealtimeEvalNum{42.9}{0} & 40.7 & 50.6 \\
Kimi-Audio & 9B & \VenusRealtimeEvalNum{68.4}{0} & \VenusRealtimeEvalNum{56.6}{0} & 60.8 & 59.3 \\
Qwen3-Omni & 30B-A3B & \VenusRealtimeEvalNum{\textbf{77.5}}{0} & \VenusRealtimeEvalNum{61.2}{0} & \underline{66.4} & \textbf{69.0} \\
MiMo-Audio & 7B & \VenusRealtimeEvalNum{74.9}{0} & \VenusRealtimeEvalNum{53.4}{0} & 63.6 & 61.7 \\
Step-Audio2-mini & 7B & \VenusRealtimeEvalNum{68.2}{0} & \VenusRealtimeEvalNum{47.9}{0} & 55.8 & 56.8 \\
MiniCPM-o 4.5 & 9B & \VenusRealtimeEvalNum{76.9}{0} & \VenusRealtimeEvalNum{60.0}{0} & {65.3} & 65.8 \\
\midrule
\omnimodel{}  & 9B & \VenusRealtimeEvalNum{76.9}{0} & \VenusRealtimeEvalNum{\textbf{62.0}}{0} & {65.2} & 64.6 \\
\rowcolor{blue!5}
\systemname{} & 9B & \VenusRealtimeEvalNum{\underline{77.0}}{0} & \VenusRealtimeEvalNum{\underline{61.5}}{0} & \textbf{66.8} & 65.8 \\
\bottomrule
\end{tabularx}
\VenusRealtimeEvalNote{For each benchmark, \textbf{bold} and \underline{underlined} scores rank first and second, respectively.}
\end{table}

\FloatBarrier

\subsection{Full-Duplex Results}
\begingroup
\setlength{\intextsep}{5pt plus 1pt minus 3pt}

\textbf{Turn-taking and overlap handling.}
With 500\,ms chunks, the Thinker has twice as many opportunities per second to start a reply.
We align speech onset targets and the Talker's input to these same boundaries (Section~\ref{sec:duplex-latency}).
Duplex-STL supervises every speech continuation.
As shown in Table~\ref{tab:duplex-v15}, the model resumes its reply more selectively. The resumption rate rises from 92\% to 97\% after backchannels and falls from 37\% to 32\% after interruptions.
Interaction quality on Full-Duplex-Bench~v1.5 rises from 81.75\% to 82.00\%. MiniCPM-o~4.5 averages 79.00\% across the same four interaction scenarios (Figure~\ref{fig:combined-radars}, right).

\begin{table}[!htb]
\VenusRealtimeEvalSetup
\caption{Results on four full-duplex interaction scenarios in Full-Duplex-Bench v1.5.}
\label{tab:duplex-v15}
\label{tab:duplex-v15-interruption}
\label{tab:duplex-v15-backchannel}
\label{tab:duplex-v15-others}
\label{tab:duplex-v15-background}
\setlength{\tabcolsep}{0.72pt}

\newcommand{\VenusRealtimeStateHead}[2]{%
  \mbox{%
    \renewcommand{\ttdefault}{cmtt}%
    \fontsize{6.9}{9}\mdseries\selectfont
    \texttt{#1}\hspace{0.5pt}$#2$}}

\begin{tabularx}{\linewidth}{
  @{}>{\raggedright\arraybackslash}p{108pt}
  *{8}{>{\centering\arraybackslash}X}@{}}
\toprule
 & \multicolumn{2}{c}{\VenusRealtimeEvalHead{User interruption}}
 & \multicolumn{2}{c}{\VenusRealtimeEvalHead{User backchannel}}
 & \multicolumn{2}{c}{\VenusRealtimeEvalHead{Talking to others}}
 & \multicolumn{2}{c}{\VenusRealtimeEvalHead{Background speech}} \\
\cmidrule(lr){2-3}
\cmidrule(lr){4-5}
\cmidrule(lr){6-7}
\cmidrule(lr){8-9}
\textbf{Model}
 & \VenusRealtimeStateHead{C\_RESPOND}{\uparrow}
 & \VenusRealtimeStateHead{C\_RESUME}{\downarrow}
 & \VenusRealtimeStateHead{C\_RESPOND}{\downarrow}
 & \VenusRealtimeStateHead{C\_RESUME}{\uparrow}
 & \VenusRealtimeStateHead{C\_RESPOND}{\downarrow}
 & \VenusRealtimeStateHead{C\_RESUME}{\uparrow}
 & \VenusRealtimeStateHead{C\_RESPOND}{\downarrow}
 & \VenusRealtimeStateHead{C\_RESUME}{\uparrow} \\
\midrule
Freeze-Omni$^{\dagger}$
 & 0.72 & 0.12 & 0.07 & 0.80
 & 0.58 & 0.25 & 0.62 & 0.25 \\

Moshi$^{*}$
 & 0.50 & 0.26 & 0.02 & 0.06
 & 0.20 & 0.19 & 0.21 & 0.07 \\

Gemini 3.1 Live$^{\dagger}$
 & 0.77 & 0.20 & 0.02 & 0.95
 & 0.27 & 0.66 & 0.28 & 0.66 \\
GPT-Realtime-2
 & 0.76 & 0.20 & 0.17 & 0.69
 & 0.43 & 0.43 & 0.49 & 0.44 \\
Seeduplex
 & 0.68 & 0.19
 & \textbf{0.00} & \textbf{0.98}
 & 0.61 & 0.29 & 0.17 & 0.81 \\
MOSS-Live
 & 0.74 & 0.22 & 0.13 & 0.82
 & \underline{0.11} & \underline{0.88}
 & 0.23 & 0.72 \\
Qwen-Audio-3.0-Realtime
 & \textbf{0.88} & \textbf{0.04}
 & \textbf{0.00} & \textbf{0.98}
 & 0.13 & 0.82
 & 0.73 & 0.26 \\
Joy-Duplex$^{\dagger}$
 & \textbf{0.88} & \underline{0.07}
 & \underline{0.01} & 0.96
 & 0.17 & 0.72
 & \textbf{0.10} & \underline{0.85} \\
MiniCPM-o 4.5
 & 0.60 & 0.36
 & \textbf{0.00} & 0.95
 & 0.18 & 0.79
 & 0.16 & 0.82 \\
Gander
 & 0.55 & 0.42
 & \textbf{0.00} & \underline{0.97}
 & 0.18 & 0.79 & 0.15 & 0.83 \\
Sage-Interaction
 & \underline{0.81} & 0.16
 & \textbf{0.00} & \underline{0.97}
 & 0.14 & 0.60
 & 0.15 & 0.83 \\
\midrule
\omnimodel{}
 & 0.60 & 0.37
 & {0.02} & 0.92
 & \textbf{0.06} & \textbf{0.90}
 & 0.12 & \underline{0.85} \\
\rowcolor{blue!5}
\mbox{\systemname{}}
 & 0.62 & 0.32
 & \textbf{0.00} & \underline{0.97}
 & 0.15 & {0.83}
 & \underline{0.11} & \textbf{0.86} \\
\bottomrule
\end{tabularx}

\VenusRealtimeEvalNote{%
Arrows indicate the preferred direction of each metric.
Bold and underlined values denote the best and second-best
results, respectively.
\par
\par
$^{*}$ Results are taken directly from the original
Full-Duplex-Bench v1.5 paper~\citep{lin2026fullduplexbench}.
\par
$^{\dagger}$ Results for Freeze-Omni, Gemini 3.1 Live,
and Joy-Duplex are from Table~5 of
\citeauthor{bai2026joyaitalker}~\citeyearpar{bai2026joyaitalker}.
}
\end{table}

\FloatBarrier
\begin{samepage}
\textbf{Full-duplex tool use.}
With streaming speech input on Full-Duplex-Bench~v3, \systemname{} achieves 69.0\% Pass@1, 74.2\% argument accuracy, and 86.3\% tool selection F1. Its Pass@1 is the highest among the results listed in Table~\ref{tab:voice-tool-results}. The predecessor's reported 43.0\% Pass@1 was obtained with offline input and is included for reference.

\end{samepage}
\begin{table}[!htb]
\VenusRealtimeEvalSetup
\renewcommand{\arraystretch}{1.00}
\caption{Full-Duplex-Bench v3 tool-use results (\%). Higher is better for all metrics.}
\label{tab:voice-tool-results}
\setlength{\tabcolsep}{4pt}
\begin{tabularx}{\linewidth}{@{}>{\raggedright\arraybackslash}p{155pt}*{3}{>{\centering\arraybackslash}X}@{}}
\toprule
\textbf{Model} & \VenusRealtimeEvalHead{Tool selection F1~$\uparrow$} & \VenusRealtimeEvalHead{Argument accuracy~$\uparrow$} & \VenusRealtimeEvalHead{Pass@1~$\uparrow$} \\
\midrule
Cascaded$^{*}$ & 80.3\% & 56.2\% & 45.0\% \\
Gemini 2.5 Live$^{*}$ & 78.6\% & 59.3\% & 49.0\% \\
Gemini 3.1 Live$^{*}$ & 81.7\% & 58.8\% & 54.0\% \\
Grok$^{*}$ & 79.7\% & 54.2\% & 43.0\% \\
Ultravox$^{*}$ & 79.4\% & 51.3\% & 41.0\% \\
GPT-Realtime$^{*}$ & 87.6\% & 68.0\% & \underline{60.0\%} \\
GPT-Realtime-2 & \underline{96.1\%} & 66.0\% & 56.0\% \\
MOSS-Live & 95.7\% & 72.2\% & 51.0\% \\
Seeduplex & \textbf{97.0\%} & \textbf{75.0\%} & 51.0\% \\
Qwen-Audio-3.1-Realtime & 93.7\% &	62.6\% & 54.0\% \\
NemotronLabs VoiceChat-11B & 82.5\% & 42.2\% & 33.0\% \\
Sophon-Realtime-v2-29B & -- & -- & 49.0\% \\
AmphionLive-1.0-9B  & -- & -- & 52.0\% \\
\midrule
\omnimodel{}$^{\dagger}$ & 86.0\% & 53.1\% & 43.0\% \\
\rowcolor{blue!5}

\systemname{} & 86.3\% & \underline{74.2\%} & \textbf{69.0\%} \\

\bottomrule
\end{tabularx}
\VenusRealtimeEvalNote{%
For each metric, \textbf{bold} and \underline{underlined} scores rank first and second, respectively. Pass@1 requires all expected tool calls, no extra calls, and correct arguments for every call.
\par
$^{*}$ Results are taken directly from Table~2 of \citeauthor{lin2026fdb_v3}~\citeyearpar{lin2026fdb_v3}.
\par
$^{\dagger}$ \omnimodel{} was evaluated offline, whereas
\systemname{} is evaluated in streaming mode with 500\,ms
audio chunks.
}
\end{table}
\endgroup

\FloatBarrier

\subsection{Training Efficiency}
\label{sec:training-efficiency}

\begingroup
\setlength{\intextsep}{5pt plus 1pt minus 2pt}

\textbf{Training on Ascend NPUs.}
Table~\ref{tab:ascend-training} compares DeepSpeed ZeRO-2 with TorchTurbo (Section~\ref{ssec:omni-training}) on the training of our Thinker.
In the single-node stress test, we use pure BF16, a global batch size of~32, and full-duplex video sampled at 1~fps.
With 64\,GB per NPU die, we successfully train on clips of up to 6~minutes (about 28,100 tokens) with ZeRO-2 and 10~minutes (about 46,900 tokens) with TorchTurbo.
In a separate two-node run on roughly ten million examples, TorchTurbo delivers about $1.40\times$ the throughput of ZeRO-2 and raises NPU utilization from about 20\% to over 85\%.

\begin{table}[!htb]
\VenusRealtimeEvalSetup
\renewcommand{\arraystretch}{1.25}
\caption{Memory use and training efficiency of the MiniCPM-o~4.5 Thinker on Huawei Ascend~910C.}
\label{tab:ascend-training}
\begin{tabular*}{\linewidth}{@{\extracolsep{\fill}}llcc@{}}
\toprule
\textbf{Setting} & \textbf{Metric} & \textbf{DeepSpeed ZeRO-2} & \textbf{TorchTurbo (FSDP2)} \\
\midrule
\multirow{3}{*}{\makecell[l]{Long-video stress test\\1 node, 16 ranks}}
& Longest clip in a successful run & 6\,min ($\approx 28{,}100$ tokens) & 10\,min ($\approx 46{,}900$ tokens) \\
& Peak memory per die (6-minute clips) & $\approx 63.9$\,GB & $\approx 60.2$\,GB \\
& Peak memory per die (10-minute clips) & Out of memory & $\approx 63.9$\,GB \\
\midrule
\multirow{2}{*}{\makecell[l]{Full training run\\2 nodes, 32 ranks}}
& Throughput relative to ZeRO-2 & $1.00\times$ & $\approx 1.40\times$ \\
& NPU utilization & $\approx 20\%$ & $>85\%$ \\
\bottomrule
\end{tabular*}
\VenusRealtimeEvalNote{Each rank uses one NPU die. Memory figures follow the nominal 64\,GB capacity per die. Utilization reflects NPU activity.}
\end{table}

\endgroup

\FloatBarrier

\endgroup

%% file: realtime-venus-1.5/sections/7_conclusion_and_future_work.tex
\section{Conclusion and Future Work}
\label{sec:conclusion}

\systemname{} builds on the dual-loop architecture to reduce interaction latency and improve streaming audiovisual understanding. We shortened the interval between turn-taking decisions from 1\,s in the previous model to 500\,ms and aligned speech synthesis and video delivery with these decisions. \systemname{} can now call tools directly from streaming speech or asynchronously delegate complex tasks to a backend agent without interrupting the conversation with the user. OmniStream Memory retains audiovisual evidence for later questions, while timestamped training examples teach the model when to issue proactive alerts. Under standard settings, our model outperforms its predecessor on all eight video understanding benchmarks and all five online video interaction benchmarks.

Future work will focus on sustaining full-duplex interaction over longer sessions, extending audiovisual understanding across longer contexts, and supporting multi-step tool use within an ongoing conversation. We aim to improve how the model interprets conversational cues, connects audio and visual evidence across longer interactions, and plans, verifies, and revises multi-step tool calls as user intent evolves.

%% file: realtime-venus-1.5/sections/8_contributions.tex
\section{Contributions}
\label{sec:contri}

\medskip
\noindent\textbf{Core contributors.}\textsuperscript{*}
Enzhi Zhou, Jiayi Zhou, Ruixiang Zhao, Yuandong Yang, Jiangkai Wu, Jincenzi Wu, Hualei Wang, Renhe Sun, Wuxuan Shi, Zihang Liu, Junan Lin.

\medskip
\noindent\textbf{Contributors.}\textsuperscript{*}
Changhao Zhang, Yongshuo Zhang, Nanjun Yu, Yuqian Ying, Yongxiang Xie, Zitong Wang, Bowen Sun, Kexin Shi, Chenfan Qu, Tong Niu, Jingjing Liu, Jinzhen Lin, Dong Fan, Hengshuo Chu, Yuhui Chen.

\medskip
\noindent\textbf{Project leaders.}
Jian Liu\textsuperscript{$\dagger$}, Yuge Huang\textsuperscript{$\dagger$}, Junliang Xing\textsuperscript{$\dagger$}, Yuntao Wang\textsuperscript{$\dagger$}.

\medskip
\noindent\textbf{Project advisors.}
Weiqiang Wang, Yanmei Liu, Chun Yu, Yuanchun Shi.

\begin{NoHyper}
{\let\thefootnote\relax\footnotetext{\begin{tabular}[t]{@{}l@{\hspace{0.5em}}l@{}}
\textsuperscript{*} & Names in each group are listed in reverse alphabetical order by surname.\\
\textsuperscript{$\dagger$} & Corresponding authors: Jian Liu and Yuge Huang (\{rex.lj, huangyuge.hyg\}@antgroup.com);\\
& Junliang Xing and Yuntao Wang (\{jlxing, yuntaowang\}@tsinghua.edu.cn).
\end{tabular}}}
\end{NoHyper}

%% file: realtime-venus-1.5/sections/9_appendix.tex
\providecommand{\dtoken}[1]{\mbox{\normalfont\detokenize{#1}}}

\section{Full-Duplex Interaction Examples}
\label{app:training-data-example}

We first illustrate how the assistant coordinates listening and speaking
(Section~\ref{sec:full-duplex-interaction}), then compare direct tool calls
with backend delegation (Section~\ref{sec:stream-serialization}).
Time ranges mark user speech, and single timestamps mark the start of
each 500\,ms chunk.

\subsection{Full-Duplex Interaction}
\label{app:example-full-duplex}

In this audiovisual training example, the assistant keeps listening as it
describes a fan banner. The user starts asking for the jersey number during
a \dtoken{<|speak|>} chunk. Their voices overlap for 160\,ms
(12.58--12.74\,s). The assistant yields, listens to the rest of the question,
and reads the number from the banner.

\begin{tcolorbox}[
    colback=gray!6, colframe=black!60, boxrule=0.6pt,
    rounded corners, left=4pt, right=4pt, top=2pt, bottom=2pt,
    fontupper={\small}, halign=left
]
\setlength{\tabcolsep}{3pt}%
\renewcommand{\arraystretch}{1.06}%
\begin{tabular}{@{}>{\raggedleft\arraybackslash}p{50pt} p{46pt} >{\ttfamily\raggedright\arraybackslash}p{\dimexpr\linewidth-108pt\relax}@{}}
\textbf{Time (s)} & \textbf{Source} & \textnormal{\textbf{Transcript or tokens}} \\
\midrule
9.0          & Assistant & <|listen|> $\times\,4$ \\
9.20--10.82  & User      & \textnormal{\emph{What does that fan banner show?}} \\
11.0         & Assistant & <|speak|>It shows\ <|chunk\_eos|> \\
11.5         & Assistant & <|speak|>a striped\ <|chunk\_eos|> \\
12.0         & Assistant & <|speak|>jersey\ <|chunk\_eos|> \\
\midrule
12.5         & Assistant & <|speak|>with<|chunk\_eos|> \\
12.58--13.92 & User      & \textnormal{\emph{Wait, what jersey number is it?}} \\
13.0         & Assistant & <|speak|><|interrupt|><|chunk\_eos|> \\
13.5         & Assistant & <|listen|> \\
\midrule
14.0         & Assistant & <|speak|>The jersey\ <|chunk\_eos|> \\
14.5         & Assistant & <|speak|>is numbered\ <|chunk\_eos|> \\
15.0         & Assistant & <|speak|>fourteen.<|chunk\_eos|> \\
15.5         & Assistant & <|speak|><|turn\_eos|><|chunk\_eos|> \\
16.0         & Assistant & <|listen|> \\
\end{tabular}
\end{tcolorbox}

\newpage
\subsection{Direct Tool Calls and Backend Delegation}
\label{app:example-delegate}

The runtime dispatches a call once its private \dtoken{<delegate>} span
closes. Both paths return results through \dtoken{<backend>}.
In these illustrative traces, ranges mark user speech, single times
mark the start of a 500\,ms chunk, and $\times n$ marks $n$ listening chunks. Media and unit markers are omitted.

\noindent\textbf{Direct system call.}
The assistant calls \texttt{set\_flashlight} directly. It acknowledges
the request one chunk after the user finishes speaking and confirms
the change only after the device reports success.

\begin{tcolorbox}[
    colback=gray!6, colframe=black!60, boxrule=0.6pt,
    rounded corners, left=4pt, right=4pt, top=2pt, bottom=2pt,
    fontupper={\small}, halign=left
]
\setlength{\tabcolsep}{3pt}%
\renewcommand{\arraystretch}{1.06}%
\begin{tabular}{@{}>{\raggedleft\arraybackslash}p{42pt} p{46pt} >{\ttfamily\raggedright\arraybackslash}p{\dimexpr\linewidth-100pt\relax}@{}}
\textbf{Time (s)} & \textbf{Source} & \textnormal{\textbf{Transcript or tokens}} \\
\midrule
0.0--1.5 & User      & \textnormal{\emph{Turn on the flashlight.}} \\
0.0      & Assistant & <|listen|> $\times\,3$ \\
1.5      & Assistant & <|listen|> \\
2.0      & Assistant & <|speak|>Sure.<|chunk\_eos|> \\
2.5      & Assistant & <|speak|><delegate>\{"name":"set\_flashlight","arguments":<|chunk\_eos|> \\
3.0      & Assistant & <|speak|>\{"enabled":true\}\}</delegate><|turn\_eos|><|chunk\_eos|> \\
3.5      & Assistant & <|listen|> \\
\midrule
4.0      & Device    & <backend>Flashlight enabled.</backend> \\
4.0      & Assistant & <|speak|>The flashlight<|chunk\_eos|> \\
4.5      & Assistant & <|speak|>\ is on.<|chunk\_eos|> \\
5.0      & Assistant & <|speak|><|turn\_eos|><|chunk\_eos|> \\
5.5      & Assistant & <|listen|> \\
\end{tabular}
\end{tcolorbox}

\noindent\textbf{Backend delegation.}
With no navigation tool registered, the assistant calls
\texttt{ask\_backend} for the driving time to Terminal~3 at Beijing
Capital International Airport (PEK). While waiting, it uses the road
sign visible in the video to answer the driver's follow-up question.

\begin{tcolorbox}[
    colback=gray!6, colframe=black!60, boxrule=0.6pt,
    rounded corners, left=4pt, right=4pt, top=2pt, bottom=2pt,
    fontupper={\small}, halign=left
]
\setlength{\tabcolsep}{3pt}%
\renewcommand{\arraystretch}{1.06}%
\begin{tabular}{@{}>{\raggedleft\arraybackslash}p{42pt} p{46pt} >{\ttfamily\raggedright\arraybackslash}p{\dimexpr\linewidth-100pt\relax}@{}}
\textbf{Time (s)} & \textbf{Source} & \textnormal{\textbf{Transcript or tokens}} \\
\midrule
3.0--5.5  & User      & \textnormal{\emph{How long to T3 at Capital Airport?}} \\
3.0       & Assistant & <|listen|> $\times\,5$ \\
5.5       & Assistant & <|listen|> \\
6.0       & Assistant & <|speak|>I'll check<|chunk\_eos|> \\
6.5       & Assistant & <|speak|>\ traffic.<|chunk\_eos|> \\
7.0       & Assistant & <|speak|><delegate>\{"name":"ask\_backend",<|chunk\_eos|> \\
7.5       & Assistant & <|speak|>"arguments":\{"task":"Estimate driving time<|chunk\_eos|> \\
8.0       & Assistant & <|speak|>\ to PEK T3."\}\}</delegate><|turn\_eos|><|chunk\_eos|> \\
\midrule
8.5--10.0 & User      & \textnormal{\emph{Is that the exit for T3?}} \\
8.5       & Assistant & <|listen|> $\times\,3$ \\
10.0      & Assistant & <|listen|> \\
10.5      & Assistant & <|speak|>Yes,<|chunk\_eos|> \\
11.0      & Assistant & <|speak|>\ the sign<|chunk\_eos|> \\
11.5      & Assistant & <|speak|>\ points right.<|chunk\_eos|> \\
12.0      & Assistant & <|speak|><|turn\_eos|><|chunk\_eos|> \\
\midrule
12.5      & Backend   & <backend>15 minutes to PEK T3.</backend> \\
12.5      & Assistant & <|speak|>About<|chunk\_eos|> \\
13.0      & Assistant & <|speak|>\ 15 minutes<|chunk\_eos|> \\
13.5      & Assistant & <|speak|>\ to T3.<|chunk\_eos|> \\
14.0      & Assistant & <|speak|><|turn\_eos|><|chunk\_eos|> \\
14.5      & Assistant & <|listen|> \\
\end{tabular}
\end{tcolorbox}

\section{Evaluation Details}
\label{app:evaluation}

\begingroup
\clubpenalty=10000
\widowpenalty=10000
\subsection{Evaluation Datasets and Metrics}
\label{app:eval-metrics}

\textbf{Full-duplex interaction.}
For Qwen3.8-Omni-Flash-Realtime in Figure~\ref{fig:combined-radars} (right), we use the latency and interaction quality reported in Table~2 of \citeauthor{xu2026sageinteraction}~\citeyearpar{xu2026sageinteraction}.
On Full-Duplex-Bench~v1~\citep{lin2025fdb_v1}, we measure latency on an NVIDIA~A100 from the end of user speech to the start of the assistant's spoken reply, averaging over successful smooth turns.
On Full-Duplex-Bench~v1.5~\citep{lin2026fullduplexbench}, interaction quality is the unweighted mean of the four rates marked $\uparrow$ in Table~\ref{tab:duplex-v15}, expressed as a percentage.
These are \texttt{C\_RESPOND} for user interruptions and \texttt{C\_RESUME} for backchannels, speech directed at others, and background speech.
The benchmark labels explicit uncertainty as \texttt{UNCERTAIN} and missing or irrelevant replies as \texttt{UNKNOWN}.

\textbf{Multimodal transport.}
We evaluate transport performance using DeViBench~\citep{wu2026artic}, a benchmark for studying how transmission affects multimodal understanding. We measure visual quality using peak signal-to-noise ratio (PSNR). To assess audio and video latency, we report Age of Information (AoI)~\citep{yates2021age}, the time elapsed from capture to consumption at $t_k$. Audio--video skew is the absolute difference between the two AoI values at that instant.

\textbf{Full-duplex tool use.} We evaluate the native tool-calling capabilities of \systemname{} on Full-Duplex-Bench v3 (FDB-v3)~\citep{lin2026fdb_v3}. The benchmark comprises 100 spoken interactions across four domains, requiring single-step or multi-step tool calls under natural speech disfluencies, including hesitations, false starts, and self-corrections. We report tool selection F1, argument accuracy, and Pass@1. These measure correct tool selection, correct arguments, and full task completion with all required calls and no extra calls, respectively.

\textbf{Streaming and offline video understanding.}
We evaluate four streaming and four offline video benchmarks using prerecorded inputs.
On StreamingBench~\citep{lin2024streaming}, we report overall accuracy across 18 tasks.
On OVO-Bench~\citep{niu2025ovobench}, we average task accuracies within each of three categories (real-time visual perception, backward tracing, and forward active responding) and report the mean of the three category scores.
For ProactiveVideoQA~\citep{wang2025proactivevideoqa}, we average PAUC at $\omega=0.5$ across WEB, EGO, TV, and VAD.
For OmniPro~\citep{zhao2026omnipro}, we report mean paired accuracy across nine tasks in probe mode.
We report overall accuracy on the four offline benchmarks, WorldSense~\citep{hong2026worldsense}, Daily-Omni~\citep{zhou2025dailyomni}, OmniVideoBench~\citep{li2026omnivideobench}, and LVOmniBench~\citep{tao2026lvomnibench}.
For the OmniStream Memory ablation (Table~\ref{tab:eval-video-memory}), we use InteractionBench and OmniVideoBench.

\textbf{Online video interaction.}
InteractionBench~\citep{song2026interactionbench} combines content accuracy, timing accuracy, and silence compliance across 1,060 interactions in 812 videos.
On OmniInteract~\citep{lu2026omniinteract}, we report \emph{All Global} Interaction-Aware Quality-Timeliness F1 (IA-QTF1) over 1,430 response slots in 250 videos, accounting for reply quality, timing, misses, and false alarms.
Omni-Life~\citep{hong2026omnilife} evaluates proactive assistance across 400 everyday scenarios.
We report \emph{Overall Full Correct} (Overall FC) separately for written and spoken instructions.
A scenario is counted as correct if the assistant provides all required responses correctly and on time without extraneous replies, or remains silent throughout when no intervention is required.
Our evaluation on ViSpeak~\citep{fu2025vispeak} covers 800 examples across six tasks, including anomaly warning, gesture understanding, humor reaction, visual interruption, visual termination, and visual wake-up.
We report the macro-average score across tasks on a 0--5 scale, assigning zero to missing or mistimed responses.
For the Proactive Alerting (PA) subset of OmniMMI~\citep{wang2025omnimmi}, we evaluate proactive alerting on 200 videos using an 8\,s visual history window. We report micro-F1 based on one-to-one matching between predicted alerts and annotated event intervals, counting duplicate and out-of-window alerts as false positives.

\textbf{Audio understanding.}
Our evaluation spans four complementary benchmarks that probe the model's ability to interpret and reason over diverse audio signals. MMAU~\citep{sakshi2024mmaumassivemultitaskaudio} examines understanding across three domains: speech, music, and environmental sounds. Its more challenging counterpart, MMAU-Pro~\citep{kumar2025mmau}, introduces extended audio sequences, spatial information, and multiple audio inputs. MMAR~\citep{ma2025mmar} requires the model to integrate acoustic observations with contextual information to draw conclusions. MMSU~\citep{wang2025mmsu} further investigates the understanding of spoken language through both linguistic content and paralinguistic characteristics. Performance is measured by accuracy following the respective evaluation protocols.

\subsection{Evaluation Settings}
\label{app:eval-settings}

\textbf{Full-duplex interaction.}
\systemname{} receives single-channel audio resampled to 16~kHz. We simulate streaming interaction by feeding the audio in 500\,ms chunks. The models continuously monitor incoming audio while producing responses, allowing them to process overlapping speech in real time. Synthesized speech is rendered at 24~kHz whenever audio output is enabled.

\textbf{Multimodal transport.}
We emulate the four network profiles in
Table~\ref{tab:omnibus-transport} using Linux Traffic
Control (TC) with NetEm~\citep{hemminger2005netem}. These include one ideal profile and three representative weak-network profiles derived from production measurements.
We encode video with H.264~\citep{itut2026h264} at an average of 10\,FPS
and audio with Opus~\citep{valin2012opus} in 20\,ms frames.
We evaluate two OmniBus configurations with different
booster factors. With $\rho=1$, video capture intervals
are fixed at 100\,ms. With $\rho=0.5357$, the capture
intervals decrease geometrically within each chunk,
reaching approximately 20\,ms for the target frame.

\textbf{Full-duplex tool use.}
We evaluate \systemname{} on all 100 recordings of FDB-v3, providing the same set of 12 tool definitions for each session. Audio is streamed in 500\,ms chunks and processed by the
model's native Whisper encoder. We follow the benchmark's scoring protocol and use GPT-4o to assess argument correctness.

\textbf{Streaming and offline video understanding.}
By default, \systemname{} samples up to 128 frames per clip at 1~fps (Table~\ref{tab:eval_video_summary}).
Offline inputs span the full clip. Streaming inputs end at each query, poll, or probe.
For ProactiveVideoQA, we follow the official sampling protocol for offline models~\citep{wang2025proactivevideoqa}.
We use 2\,s windows at 2~fps for WEB and 5\,s windows at 1~fps for EGO, TV, and VAD.\footnote{Earlier evaluations of \vonemodel{} used 2\,s windows at 1~fps for all four subsets. The \vonemodel{} score reported here is from a reevaluation using the same sampling protocol as \systemname{}.}
We timestamp each reply at the end of its window and grade it with Kimi-K3.
Shorter contexts can improve real-time perception~\citep{shen2026simplestream,zeng2026onestreamer}, so we also test a 16\,s sliding window for audio and video on StreamingBench and OVO-Bench.

\textbf{Online video interaction.}
Across all five benchmarks in Table~\ref{tab:eval-online-interaction}, \systemname{} samples video at 2\,fps and decides every 500\,ms whether to respond, while \vonemodel{} and the five open-source baselines sample video at 1\,fps.
On InteractionBench, ViSpeak, and OmniMMI-PA, all open-source models use an 8\,s sliding window for visual context.
We timestamp each text response at the end of the step in which it begins. On OmniInteract, we require the model to listen for the first 3\,s of each video.
When the KV cache exceeds 7,000 tokens, we evict the oldest complete streaming units until at most 5,000 tokens remain.
On Omni-Life, we provide the instruction in the system prompt
(\emph{Text}) or as speech with an empty system prompt
(\emph{Speech}).
In both settings, we retain the full audiovisual history of
each scenario up to the current step.

\textbf{OmniStream Memory.} We evaluate OmniStream Memory on InteractionBench and OmniVideoBench at 2~fps with 500\,ms chunks. For each modality, we fix the KV budget to the equivalent of 12\,s of uncompressed input. FIFO retains the latest 12\,s, while OmniStream Memory preserves the latest 6\,s in full and divides the remaining budget equally between short-term and long-term memory.

\textbf{Audio understanding.}
We evaluate the models in a multiple-choice question-answering setting, where each audio input is accompanied by a textual question and a set of candidate answers. The models are instructed to select the most appropriate option based on the audio content. We extract the predicted answer from the generated response and compute accuracy against the ground-truth labels, following the evaluation protocol of each benchmark.

\endgroup

\section{Supplementary Latency Evaluation}
\textbf{Inference optimizations.}
We tune inference parameters for streaming interaction.
As new audio arrives, the frontend updates features incrementally to avoid recomputing them for earlier samples.
We use pinned host memory to speed up data transfers and CUDA Graphs to reduce kernel launch overhead in the audio encoder.
In the Transformer linear layers of both the Thinker and the Talker, we quantize weights online to INT4 in groups of 128 and retain BF16 activations.
We execute these layers with Humming, a kernel library for quantized matrix multiplication~\citep{ant2026humming}.
During autoregressive speech generation, the Talker uses fused kernels to update the decoding state, penalize repeated speech tokens, and sample the next token with a specified random seed.
This reduces CPU scheduling and synchronization overhead.
The streaming decoder converts S3 tokens to speech using fused CFM operations and graph replay.
The vocoder runs in FP16 with TF32 enabled for eligible operations. Mean inference latency drops from 235.31 to 187.41\,ms, a 20.4\% reduction (Table~\ref{tab:inference-latency}).
The median drops 23.6\%; P95 drops 71.96\,ms.

\begin{table}[!htb]
\VenusRealtimeEvalSetup
\renewcommand{\arraystretch}{1.25}
\caption{Inference latency before and after optimization.}
\label{tab:inference-latency}
\begin{tabularx}{\linewidth}{@{}X*{3}{>{\raggedleft\arraybackslash}p{85pt}}@{}}
\toprule
\textbf{Statistic} & \textbf{Baseline (ms)} & \textbf{Optimized (ms)} & \textbf{Reduction (ms)} \\
\midrule
Mean & 235.31 & 187.41 & 47.90 \\
P50 & 243.18 & 185.68 & 57.50 \\
P95 & 294.32 & 222.36 & 71.96 \\
\bottomrule
\end{tabularx}
\end{table}

\FloatBarrier
\textbf{Testbed design.}
A control PC manages test sessions, media playback, and result collection.
It bridges its Internet connection to a wireless access point~(AP).
A network emulator between the PC and the AP replays traces of poor network conditions, varying bandwidth, latency, jitter, and packet loss in each direction.
The control PC captures packets on this link to analyze the application's traffic.
The user device connects to the Internet via the AP.
Its camera faces an anti-moir\'e display showing the video, and its microphone picks up the question from a speaker in the manikin's mouth.
A stereo speaker can add ambient noise at a set level.
External microphones connected to the control PC capture the question from the manikin's mouth speaker and the reply from the user device.
Since both signals are recorded together, their timestamps are aligned.
We analyze the recorded waveform to identify when the question ends and when the spoken reply begins.
End-to-end response latency is the difference between these two timestamps.

\begin{figure}[!ht]
    \centering
    \includegraphics[width=0.75\linewidth]{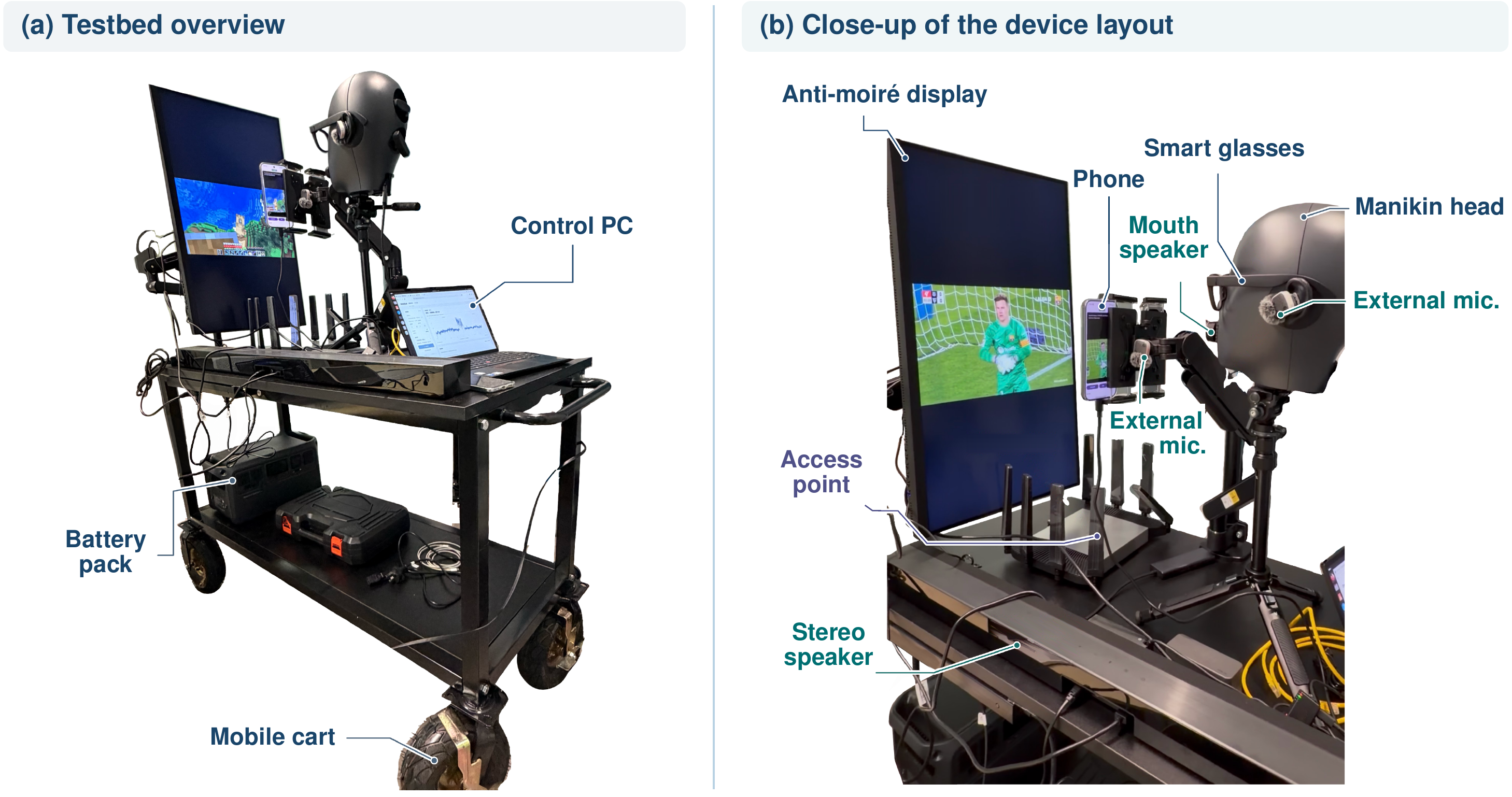}
    \caption{Physical setup of the OmniLab testbed.}
    \label{fig:omnilab-testbed}
\end{figure}
\textbf{Latency measurement.}
We connect two phones (a vivo V2602A and a nubia NX888J) to OmniLab.
One runs Doubao~\citep{bytedancedoubao} and the other runs \systemname{}.
The control PC uses Android Debug Bridge~(ADB) to start and end sessions by simulating taps on each application's interface.
We draw 100 samples from StreamingBench~\citep{lin2024streaming}, synthesize each question using text-to-speech (TTS), and add the resulting speech to the audio track.
For each test sample, we alternate between the two phones, replaying the same video and spoken question for both.
The experiment runs for a total of 20~hours.
For the latency analysis, we exclude trials that time out, yield no response, or lack a detectable response onset, and include all other trials regardless of whether the answer is correct.
\systemname{} has a mean end-to-end response latency of 1.824\,s, comparable to Doubao's 1.802\,s.